\documentclass[10pt,letterpaper]{article}
\usepackage[letterpaper,textwidth=6.75in,textheight=9in,centering]{geometry}
\usepackage{times,microtype}
\usepackage{graphicx,booktabs,subcaption}
\usepackage{amsmath,amssymb,mathtools,amsthm}
\usepackage[round,authoryear]{natbib}
\usepackage{xcolor}
\definecolor{linkblue}{RGB}{19,53,120}
\usepackage[colorlinks=true,allcolors=linkblue]{hyperref}
\renewenvironment{abstract}{{\centering\large\bfseries Abstract\par}\medskip\noindent\ignorespaces}{\par}
\newcommand{\papername}{CharmHand: Camera-Space Hand Reconstruction}
\newcommand{\papersubtitle}{via Anatomical Region Modeling}
\hypersetup{pdftitle={\papername\space\papersubtitle}}
\newcommand{\byline}[2]{\mbox{#1\textsuperscript{#2}}}
\newcommand{\institute}[2]{\mbox{\textsuperscript{#1}#2}}
\newcommand{\authorsep}{\hspace{1.15em}}

\begin{document}
\let\cite\citep
\twocolumn[{%
  \begin{minipage}{\textwidth}
    \centering
    {\fontsize{18}{21}\selectfont\bfseries
     \papername\\\papersubtitle\par}
    \bigskip

    {\large
      \byline{Xin Zhao}{1,2}\authorsep
      \byline{Pengzhan Zhou}{1\(\dagger\)}\authorsep
      \byline{Ziyi Li}{1}\authorsep
      \byline{Zhida Qin}{3}\\
      \byline{Wentao Qu}{4}\authorsep
      \byline{Chao Chen}{1}\authorsep
      \byline{Jia-Wang Bian}{2\(\dagger\)}\par}

    \medskip

    \institute{1}{Chongqing University}\quad
    \institute{2}{Nanyang Technological University}\\
    \institute{3}{Beijing Institute of Technology}\quad
    \institute{4}{Nanjing University of Science and Technology}\par

    \smallskip

    {\small
      \textsuperscript{\(\dagger\)}Corresponding author\par}
  \end{minipage}\par
  \bigskip
}]
\suppressfloats[t]

\begin{abstract}
Accurate camera-space hand mesh reconstruction from egocentric monocular RGB images is important for robot learning from human demonstrations. However, depth ambiguity and unreliable keypoint observations under occlusion hinder pose recovery. To address this, we propose CharmHand, a framework that treats anatomical hand regions as unified observations for precise camera-space pose estimation without explicitly relying on hand keypoints. A region-guided Transformer integrates regional responses, visibility, and kinematic relationships to recover wrist orientation and finger articulation from visible hand evidence. For camera-space alignment, we back-project regional boundaries into support planes to estimate wrist translation and refine rotation via variable projection. By learning a monotone risk derivative conditioned on geometric observations and the regressed wrist position, we further reduce translation correction to one-dimensional convex optimization along a geometrically constrained direction. Extensive experiments demonstrate that CharmHand achieves state-of-the-art accuracy among the evaluated single-frame reconstruction methods, highlighting the effectiveness of anatomical region modeling for this task. Project page: \url{https://zhaoxinv587.github.io/CharmHand/}.
\end{abstract}
\begin{figure}[t]
  \centering
  \includegraphics[width=\columnwidth]{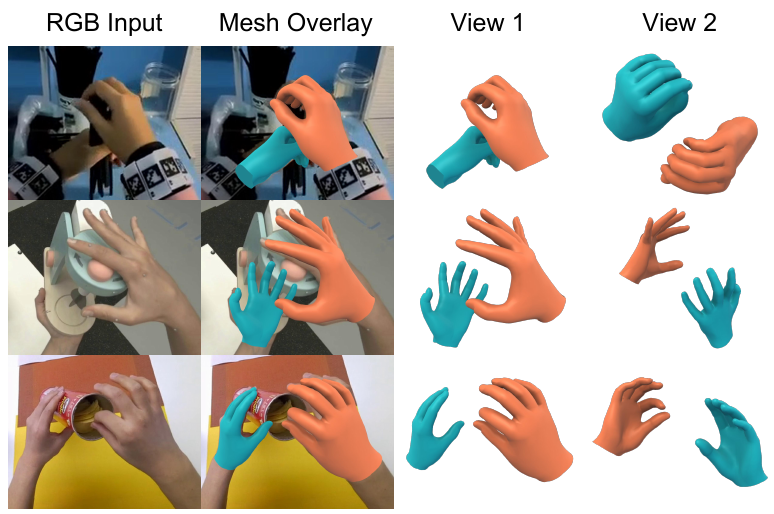}
  \caption{\textbf{Qualitative results of CharmHand.} CharmHand accurately and robustly reconstructs 3D hand meshes in camera space from a single RGB image across diverse hand poses, severe occlusions, and complex hand--object interactions.}
  \label{fig:charmhand-teaser}
\end{figure}
\section{Introduction}
\label{sec:charmhand_intro}
Monocular camera-space hand reconstruction requires estimating finger articulation, palm orientation, and camera-relative hand position. A wrist-relative mesh captures the first two, while hand position determines projection and depth. During interactions, occlusions by objects and adjacent fingers~\citep{banerjee2025hot3d} often leave multiple joint locations or 3D poses consistent with the same visual evidence. Perspective projection further couples physical hand size and camera distance, allowing similar appearances at different metric positions.

Recent methods recover hand geometry by regressing model parameters from image features~\cite{pavlakos2024reconstructing} or fitting a mesh to predicted joints and surface points~\cite{cao2026fast}. Camera-space localization commonly estimates a shared translation from correspondences between predicted 2D keypoints and wrist-relative 3D joints~\cite{valassakis2024handdgp,millerdurai2026egoforce}. Each keypoint defines a viewing ray along which the corresponding joint should lie. A large 2D keypoint localization error can cause its viewing ray to deviate from the true direction, potentially propagating errors across the hand through the shared translation, particularly under severe occlusion.

This naturally raises the question of whether the remaining visible boundaries of an anatomical region can provide additional cues when a joint's pixel location is ambiguous. Motivated by this observation, we propose CharmHand, a monocular hand reconstruction method that uses the anatomical segments defined by the MANO kinematic tree~\citep{romero2022embodied} as a unified representation for pose estimation and camera-space alignment. Given an RGB image and camera intrinsics, CharmHand predicts a patch-level response map and a visibility score for each anatomical region. Region-guided rotation decoder leverages these predictions and kinematic distances along the hand's kinematic tree to guide each rotation query toward relevant image patches. Consequently, queries associated with occluded segments can draw on visible evidence from neighboring segments. A gate combines  image features with regional features. An MLP predicts hand shape from this fused representation. Together, the rotations and shape determine a wrist-relative mesh without requiring explicit hand keypoint predictions.

To place the hand in camera space, we predict the directional extents of both the visible portion and the full projection of each region. We use regional visibility to select a boundary for each valid direction and back-project the selected line to a supporting plane passing through the camera center. For a given pose, we identify the vertex within each region that lies farthest along the corresponding plane normal. Each plane then provides a linear constraint on the shared wrist translation. This allows the supporting vertex to vary with hand pose.  We use variable projection~\citep{golub1973differentiation} to eliminate translation from the rotation update and re-estimate it for each candidate orientation. At the refined pose, we identify the lateral motion that changes the weighted plane residuals least for a unit change in depth. Along this direction, we predict the slope of the expected camera-space joint error. The resulting 1D minimization determines both the sign and magnitude of the correction.

Our contributions are summarized as follows:
\begin{itemize}
    \item We model anatomical hand regions and their kinematic relationships to recover hand pose without explicit keypoint prediction.
    \item Our support-plane formulation eliminates translation from rotation refinement via variable projection. By learning a monotone risk derivative along a geometrically constrained direction, we reduce 3D translation correction to one-dimensional convex optimization.
    \item Extensive experiments on multiple datasets demonstrate that CharmHand achieves state-of-the-art accuracy in camera-space hand mesh reconstruction, establishing anatomical region modeling as an effective paradigm for monocular hand mesh reconstruction.
\end{itemize}

\section{Related Work}
\label{sec:charmhand_related}
\textbf{Hand Mesh Reconstruction.}
Methods for recovering hand meshes from RGB images differ in the representations they predict. Parametric approaches exploit the kinematic structure of MANO~\citep{romero2022embodied}. HaMeR~\cite{pavlakos2024reconstructing} regresses model parameters using a Transformer decoder, while WiLoR~\cite{potamias2025wilor} combines a hand detector with a Transformer. Direct mesh regression approaches predict vertex coordinates. HandOS~\cite{chen2025handos} jointly models 2D joints, 3D vertices, and camera translation within a unified detection framework. FAH~\cite{cao2026fast} predicts 2D--3D correspondences for joints and surface points, aligns 16 template parts to the 3D predictions, and derives local rotations from adjacent parts' relative orientations. MaskHand~\cite{saleem2025maskhand} completes masked pose tokens using image features and 2D pose cues. CharmHand predicts MANO rotations through hand region visibility and kinematic proximity, allowing visible regions to inform the pose of occluded joints.

\textbf{Reconstruction Cues under Occlusion.}
Severe occlusion hinders hand mesh reconstruction and camera-space localization by reducing both visual and geometric cues. HandOccNet~\cite{park2022handoccnet} facilitates information exchange between visible and occluded regions. Contextual information can help infer finger articulation even when individual joints remain difficult to localize precisely in the image. HandDGP~\cite{valassakis2024handdgp} estimates translation through differentiable registration of 2D and 3D landmarks. EgoForce~\cite{millerdurai2026egoforce} incorporates forearm landmarks and aligns 3D points with their corresponding viewing rays. Video-based approaches leverage additional temporal observations. HaWoR~\citep{zhang2025hawor} combines camera-space hand motion with an estimated camera trajectory to recover world-space motion, while DewHand~\cite{suzuki2026dewhand} jointly estimates hand and camera motion. CharmHand uses anatomical regions for both rotation decoding and camera-space alignment. We estimate translation from directional boundaries, refine orientation by variable projection, and use a direct wrist prediction to condition the subsequent risk minimization.
\begin{figure*}[t]
  \centering
  \includegraphics[width=\textwidth]{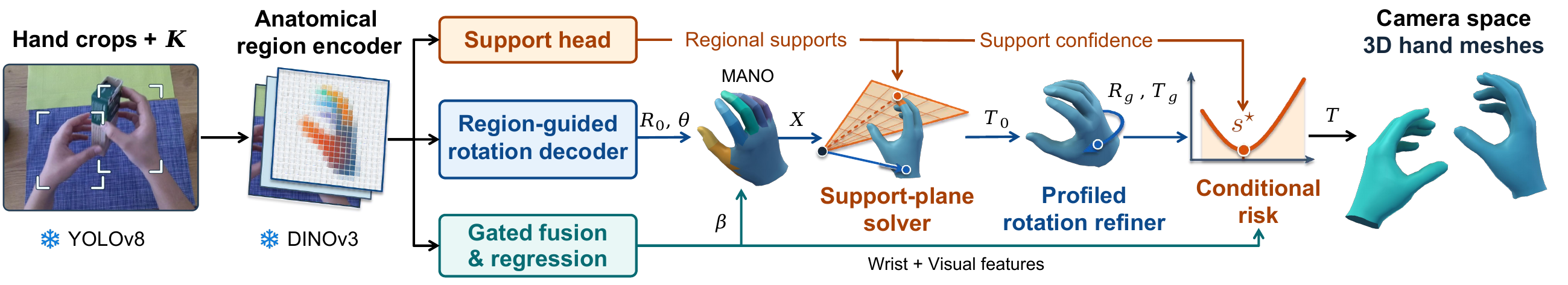}
\caption{\textbf{Overview of CharmHand.}
Given an RGB image and camera intrinsics, a frozen YOLOv8 detector identifies hands. The rotation decoder uses region responses and visibility to estimate pose. A gated fusion of global and regional features feeds the shape and wrist regressors. MANO decodes pose and shape into a wrist-relative mesh. The support-plane solver and rotation refiner estimate its geometric placement. Conditional risk minimization then uses the wrist estimate and the geometric observations to correct the translation.}
\label{fig:pipeline}
  \label{fig:charmhand_architecture}
\end{figure*}
\section{Method}
\label{sec:charmhand_method}

\subsection{Problem Formulation}
Given a monocular RGB image $I$ and camera intrinsics $K$, we reconstruct each detected hand. Following MANO~\cite{romero2022embodied}, we parameterize the hand using a global wrist rotation $R\in SO(3)$, 15 parent-relative joint rotations $\theta=(Q_1,\ldots,Q_{15})$, and shape coefficients $\beta\in\mathbb{R}^{10}$. Our network estimates the MANO parameters $(R,\theta,\beta)$ and the wrist translation $T\in\mathbb{R}^3$. We decode $(R,\theta,\beta)$ into wrist-relative vertices $X_j$ and joints $J_k$, then add $T$ to obtain the camera-space $X_j^{\mathrm{cam}}$ and $J_k^{\mathrm{cam}}$ as:
\begin{equation}
X_j^{\mathrm{cam}} = X_j + T, \quad J_k^{\mathrm{cam}} = J_k + T,
\label{eq:charm_camera}
\end{equation}
where $j=1,\ldots,778$ and $k=1,\ldots,21$. Let $\mathcal R$ denote the 16 MANO regions, comprising the palm at the wrist root and three segments per finger. We assign each template face to the region with the highest mean skinning weight over its vertices. The resulting vertex index sets $\mathcal V_r$ remain fixed.

\subsection{Anatomical Region Encoder}
\label{sec:region_encoder}
We use a pretrained YOLOv8~\cite{varghese2024yolov8} segmentation detector to obtain hand boxes and hand labels in $I$. We resize each crop to $320\times320$. Each crop is partitioned into a $20\times20$ grid of non-overlapping $16\times16$ patches. A frozen DINOv3~\cite{simeoni2025dinov3} encoder, followed by a linear projection, produces patch features $F_p\in\mathbb R^{384}$ for $p=1,\ldots,400$. Let $H_{\mathrm{crop}}$ denote the homogeneous pixel transform from the original image to the crop, including any reflection. The effective crop camera matrix is $K_{\mathrm{crop}}=H_{\mathrm{crop}}K$. See Appendix~\ref{app:charm_crops} for more details.

We learn 16 anatomical region embeddings \(g_r\in\mathbb{R}^{384}\) and a separate background embedding. Let $\mathrm{bg}$ denote the background class. The full set of classes is $\mathcal{R}^{+}=\mathcal{R}\cup\{\mathrm{bg}\}$. For each patch $p$, we compute scaled dot products between its feature $F_p$ and the class embeddings, followed by a softmax across classes to obtain the region responses $P_{r,p}=\operatorname{softmax}_{r\in\mathcal{R}^{+}} (g_r^\top F_p/\sqrt{384})$. The soft assignment allows each patch to provide evidence for multiple regions. For each region \(r\in\mathcal{R}\), we normalize responses across patches, compute the weighted mean feature and first-order appearance moments along both crop axes, and project their concatenation into a 384-D descriptor \(f_r\). We also extract eight spatial statistics from each response map. These statistics, $f_r$, and the mean feature across all patches are concatenated and fed into an MLP to predict a visibility logit $\ell_r$, yielding the region visibility score $v_r=\sigma(\ell_r)\in[0,1]$ using the sigmoid function $\sigma$. 

\subsection{Region-Guided Rotation Decoder}
\label{sec:rotation_decoder}
\begin{figure}[t]
  \centering
  \includegraphics[width=\columnwidth]{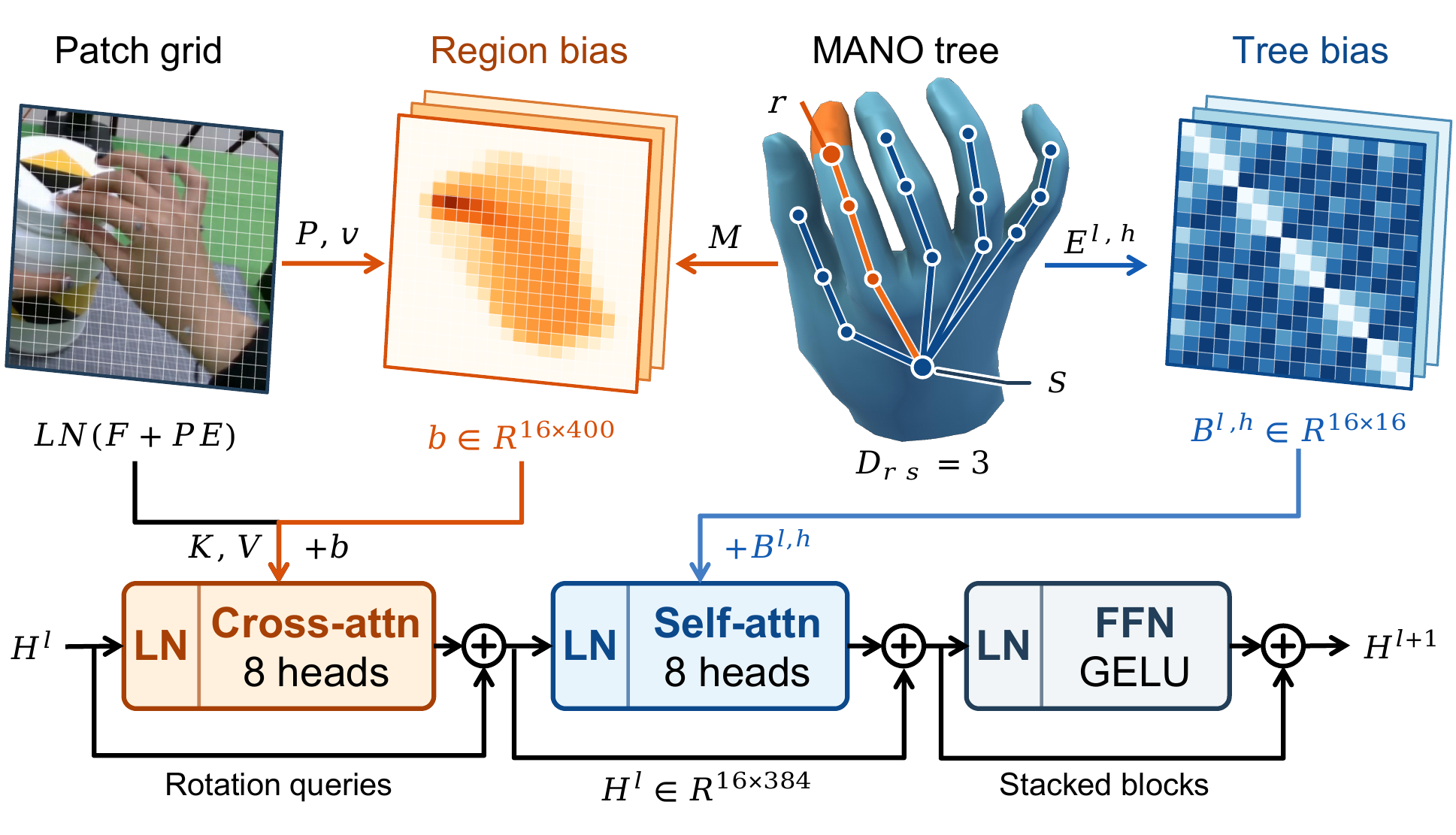}
\caption{\textbf{Region-guided Transformer block.}
Cross-attention is guided by a shared region bias derived from regional responses $P$, visibility $v$, and kinematic distances $D$.
Self-attention incorporates a learnable tree bias specific to each block and head. Both biases are added to the attention logits before softmax.}
\label{fig:block}
\end{figure}

As shown in Fig.~\ref{fig:block}, our region-guided Transformer (RGT) block uses regional responses, visibility, and kinematic relationships to guide attention. Sixteen learnable rotation queries attend to patch features $\{F_p\}_{p=1}^{400}$. We add a learned linear projection of normalized patch centers to the patch memory and a shared right-hand embedding to the queries. Each output head orthonormalizes two predicted 3-vectors and takes their cross product as the third axis.

A joint can draw visual evidence from its own region or nearby regions in the kinematic tree. For example, a visible middle segment can inform articulation when the proximal segment is occluded. Let $D_{rs}$ denote the shortest-path distance in edges between regions $r$ and $s$. For each query $r$, we compute $M_{rs}=\operatorname{softmax}_{s\in\mathcal R}(-D_{rs}/\tau)$ with $\tau=1.5$. Combining $M_{rs}$ with visibility $v_s$ and patch responses $P_{s,p}$ yields the cross-attention bias:
\begin{equation}
b_{r,p}
=
\log\!\left(
1+\frac{1-\varepsilon}{\varepsilon}
\sum_{s\in\mathcal{R}} M_{rs}v_sP_{s,p}
\right),
\end{equation}
where $\varepsilon=0.05$. We add $b_{r,p}$ to the query--patch logit before softmax. This favors patches with strong responses to visible, kinematically nearby regions while preserving access to all patches when regional cues are absent.

To capture kinematic dependencies, we add a learnable per-head bias indexed by $D_{rs}$ to self-attention logits among the 16 rotation queries. The decoder stacks multiple RGT blocks. After the final block, a dedicated head predicts wrist rotation and a shared head predicts the 15 finger joint rotations. Orthonormalization yields the initial wrist orientation $R_0$ and local rotations $\theta=(Q_1,\ldots,Q_{15})$, each in $SO(3)$.

In parallel with rotation decoding, the global patch mean $\bar F=\frac{1}{400}\sum_p F_p$ attends to the 16 regional tokens $U=(U_1,\ldots,U_{16})$. Each token combines the descriptor $f_r$ with a learned embedding for missing evidence according to visibility and peak response (Appendix~\ref{app:charm_fusion}). An attention layer extracts regional context $a$. A channel-wise gate combines this context with the global descriptor to form $z\in\mathbb R^{384}$ as:
\begin{equation}
\begin{aligned}
 a &= \operatorname{MHA}(\operatorname{LN}(\bar F),U,U),\\
 z &= \bar F+\sigma(W_g[\bar F,a]+b_g)\odot a,
\end{aligned}
\end{equation}
where $[\cdot,\cdot]$ denotes concatenation and $\odot$ denotes element-wise multiplication. A two-layer MLP maps $\operatorname{LN}(z)$ to the MANO shape coefficients $\beta$. MANO decodes $(R_0,\theta,\beta)$ into wrist-relative vertices $X_j$ and joints $J_k$. A second MLP combines $z$ with crop geometry to predict a 3D wrist position $\hat T$ for the risk model (Section~\ref{sec:charm_risk}).
\begin{figure}[t]
  \centering
  \includegraphics[width=\columnwidth]{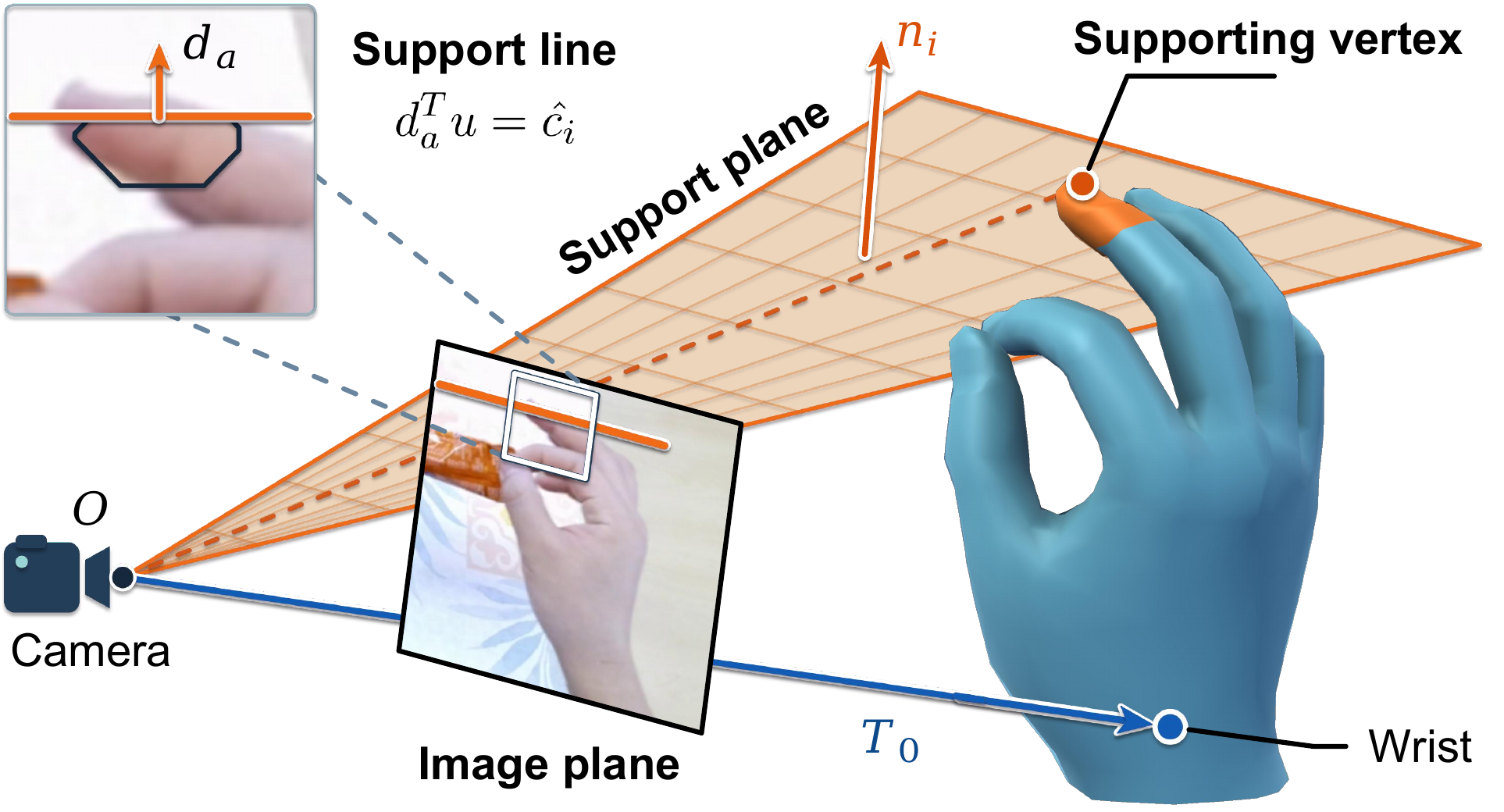}
\caption{\textbf{Support-plane translation solver.} The support line back-projects to a plane through the camera center $O$. The vertex maximizes $n_i^\top X_j$ within this region. We jointly estimate wrist translation $T_0$ from all selected constraints via Huber IRLS.}
\label{fig:solver}
\end{figure}

\subsection{Support-Plane Translation Solver}
\label{sec:support_plane_solver}
Given the wrist-relative hand mesh, we estimate wrist translation \(T_0\). As shown in Fig.~\ref{fig:solver}, each selected image boundary defines a plane constraining the translated mesh. We map crop pixels to the normalized image plane using \(K_c^{-1}\) and homogeneous normalization. For each region \(r\), we measure its projected extent along eight unit directions \(d_a\) spaced \(45^\circ\) apart. The support in direction $d_a$ is \(c_{r,a}=\max_{u\in\mathcal U_r}d_a^\top u\), where \(\mathcal U_r\) is the region's full projection.

A shared MLP takes regional descriptors and their mean, spatial statistics, visibility logits, region embeddings, and crop geometry to predict visible and full supports, along with the probability $p_{ra}^{\mathrm{valid}}$ that the full boundary lies within the usable crop. We retain directions with $p_{ra}^{\mathrm{valid}}\geq0.5$. For each retained direction, regional visibility determines the boundary type and initial weight. We select the visible support with $w_i^{(0)}=1/n_r$ if $v_r\geq0.5$ and the full support with $w_i^{(0)}=0.25/n_r$ otherwise, where $n_r$ counts retained directions in region $r$ (Appendix~\ref{app:charm_support}). Full boundaries define exact supporting planes, while occlusion can shift visible boundaries inward, yielding approximate constraints. Two additional learned confidence scores per direction capture this uncertainty exclusively for the risk predictor.

For observation $i=(r,a)$, the line $d_a^\top u=\hat c_i$ back-projects to a plane through the camera center with unit normal $n_i=[d_a^\top,-\hat c_i]^\top/\sqrt{1+\hat c_i^2}$. For $Y=(Y_x,Y_y,Y_z)^\top$ with $Y_z>0$ and $\pi(Y)=(Y_x,Y_y)^\top/Y_z$:
\begin{equation}
n_i^\top Y=\frac{Y_z}{\sqrt{1+\hat c_i^2}}
\bigl(d_a^\top\pi(Y)-\hat c_i\bigr),
\label{eq:charm_plane}
\end{equation}
where an exact full support places the region in the half-space $n_i^\top Y\leq0$, with equality at a supporting vertex. 

Since translation shifts all vertices equally, the maximum signed distance $e_i$ from region $r$ to the support plane is:
\begin{equation}
e_i(R,T)=n_i^\top T+h_i(V(R)),\quad
h_i(V)=\max_{j\in\mathcal V_r}n_i^\top X_j,
\label{eq:charm_residual}
\end{equation}
where the mesh determines the supporting vertex. Each predicted boundary thus gives a linear residual in $T$. For $m$ selected observations, we stack the plane normals $n_i^\top$ as rows of $A\in\mathbb{R}^{m\times3}$ and the mesh supports $h_i$ into $h\in\mathbb{R}^m$, yielding
the residual vector $e(R,T)=AT+h$.

The support-plane translation solver (SPTS) estimates wrist translation from the selected boundaries and wrist-relative mesh without imposing a learned depth prior. The directly regressed wrist position $\hat T$ is used exclusively as a conditioning feature for subsequent risk minimization at inference.

For fixed $R$ and $W=\operatorname{diag}(w_i)$, we solve:
\begin{equation}
 T_W(R)=\arg\min_T
 \tfrac12\|W^{1/2}(AT+h)\|_2^2
 +\tfrac{\eta}{2}\|T\|_2^2 .
\label{eq:charm_translation}
\end{equation}

The small isotropic ridge $\eta>0$ stabilizes the linear solve. The normal equations are:
\begin{equation}
 B=A^\top WA+\eta I_3,\quad
 B T_W=-A^\top W h .
\label{eq:charm_depth_system}
\end{equation}

Starting from $w_i^{(0)}$, we solve once and repeat after each of two Huber reweighting steps. At $R_0$, the resulting estimate is $T_0$. We accept it only if $W^{1/2}A$ has full column rank and is sufficiently well conditioned, and the residual and depth checks pass. Otherwise, we flag localization as invalid and retain the wrist-relative mesh. Appendix~\ref{app:charm_geometry} gives the reweighting rule and validity checks.

\subsection{Profiled Rotation Refiner}
\label{sec:profiled_rotation}
Wrist rotation and translation can induce similar shifts in projected boundaries. Starting from $(R_0,T_0)$, the profiled rotation refiner (PRR) updates wrist orientation using plane residuals after re-estimating translation.

At the current orientation $R$, let $j_i^\star$ attain the maximum in Eq.~\eqref{eq:charm_residual}. A camera-frame increment $\delta\omega\in\mathbb R^3$ updates $R$ by left multiplication with $\operatorname{Exp}([\delta\omega]_\times)$, where $[\cdot]_\times$ denotes the cross-product matrix. For a unique maximizing vertex, the support derivative at zero is:
\begin{equation}
\mathcal J_i=\left(X_{j_i^\star}(R)\times n_i\right)^\top,
\label{eq:charm_row}
\end{equation}
where we linearize one active branch and stack these rows gives $\mathcal J\in\mathbb R^{m\times3}$. Following~\cite{golub1973differentiation}, we eliminate translation from rotation update. For one linearization, we fix the last Huber weights and the corresponding $\eta$. Differentiating Eq.~\eqref{eq:charm_depth_system} yields the translation derivative and the profiled Jacobian:
\begin{equation}
\begin{aligned}
 D_\omega T_W &=-B^{-1}A^\top W\mathcal J,\\
 \mathcal J_{\mathrm{prof}}&=\mathcal J+A D_\omega T_W .
\end{aligned}
\label{eq:charm_profile}
\end{equation}

With $e=AT_W+h$, the damped Gauss--Newton satisfies:
\begin{equation}
(\mathcal J_{\mathrm{prof}}^\top W\mathcal J_{\mathrm{prof}}+\lambda I_3)\delta\omega
=-\mathcal J_{\mathrm{prof}}^\top W e,
\label{eq:charm_step}
\end{equation}
where $\lambda>0$ controls rotational damping. We skip the update if $\sigma_{\min}(W^{1/2}\mathcal J_{\mathrm{prof}})$ indicates underconstrained rotation. Otherwise, we test the capped increment at scales $1$, $1/2$, then $1/4$, recomputing supporting vertices and re-solving for translation each time. We accept the valid pair sufficiently reducing the Huber objective $\sum_i w_i^{(0)}H_\kappa(e_i)$, retaining the current estimate otherwise. After at most two iterations, $(R_g,T_g)$ anchors translation correction. Appendix~\ref{app:charm_geometry} gives the update and acceptance criteria.
\begin{table*}[t]
\caption{\textbf{Quantitative comparison on in-domain datasets.} We report F1 in $\%$, all MPJPE in mm, 2D error in px,
and Jitter in mm/frame$^2$.
Metrics are macro-averaged across all test sets and our method performs the best across all metrics. \textbf{Bold} indicates the best results.}
\label{tab:egohandbench-single-frame}
\centering
\resizebox{\textwidth}{!}{%
\begin{tabular}{@{}l*{11}{c}@{}}
\toprule
    & \multicolumn{6}{c}{All test hands (Penalized)}
    & \multicolumn{5}{c}{Common detected hands (Unpenalized)} \\
\cmidrule(lr){2-7}\cmidrule(l){8-12}
    Method
    & F1$\uparrow$
    & CS-MPJPE$\downarrow$
    & MPJPE$\downarrow$
    & PA-MPJPE$\downarrow$
    & 2D$\downarrow$
    & Jitter$\downarrow$
    & CS-MPJPE$\downarrow$
    & MPJPE$\downarrow$
    & PA-MPJPE$\downarrow$
    & 2D$\downarrow$
    & Jitter$\downarrow$ \\
\midrule
    WildHands  & 91.33 & 82.21 & 35.86 & 12.58 & 35.12 & 16.55 & 53.06 & 28.85 & 8.88  & 18.67 & 14.40 \\
    InterWild  & 93.24 & 69.59 & 30.02 & 10.35 & 21.77 & 22.40 & 56.11 & 26.53 & 9.10  & 17.92 & 17.55 \\
    HaMeR      & 92.08 & 76.10 & 23.28 & 10.60 & 26.32 & 13.83 & 46.30 & 14.29 & 6.57  & 10.10  & 12.28 \\
    EgoForce   & 92.52 & 69.94 & 27.30 & 10.41 & 28.04 & 14.24 & 34.31 & 15.22 & 6.03  & 9.99  & 11.57 \\
    HandDGP    & 96.11 & 73.22 & 36.75 & 13.93 & 21.20 & 13.09 & 46.45 & 29.99 & 11.91 & 12.59 & 10.20  \\
    EgoHandICL & 96.09 & 48.08 & 18.20 & 7.99  & 13.95 & 12.99 & 29.98 & 11.90 & 5.82  & 6.40  & 10.93 \\
    WiLoR      & 96.15 & 48.43 & 18.14 & 7.89  & 13.88 & 11.83 & 30.17 & 11.81 & 5.71  & 6.33  & 10.05  \\
\midrule
    \textbf{CharmHand (Ours)}
    & \textbf{99.02}
    & \textbf{25.55}
    & \textbf{11.57}
    & \textbf{5.77}
    & \textbf{6.74}
    & \textbf{9.24}
    & \textbf{20.58}
    & \textbf{9.99}
    & \textbf{5.03}
    & \textbf{4.96}
    & \textbf{8.54} \\
\bottomrule
\end{tabular}%
}
\end{table*}
\begin{table*}[t]
\caption{\textbf{Quantitative comparison on an in-the-wild dataset.} We report F1 in \%, all three MPJPE metrics in mm, 2D error in px, and Jitter in mm/frame$^2$. Our method performs best across all metrics. \textbf{Bold} indicates the best results.
}
\label{tab:charmhand-gen-humanego}
\centering
\resizebox{\textwidth}{!}{%
\begin{tabular}{@{}l*{11}{c}@{}}
\toprule
    & \multicolumn{6}{c}{All test hands (Penalized)}
    & \multicolumn{5}{c}{Common detected hands (Unpenalized)} \\
\cmidrule(lr){2-7}\cmidrule(l){8-12}
    Method
    & F1$\uparrow$
    & CS-MPJPE$\downarrow$
    & MPJPE$\downarrow$
    & PA-MPJPE$\downarrow$
    & 2D$\downarrow$
    & Jitter$\downarrow$
    & CS-MPJPE$\downarrow$
    & MPJPE$\downarrow$
    & PA-MPJPE$\downarrow$
    & 2D$\downarrow$
    & Jitter$\downarrow$ \\
\midrule
    WildHands  & 95.58 & 105.08 & 40.52 & 9.50  & 23.17 & 16.33 & 74.52 & 36.15 & 8.54 & 14.90 & 13.90 \\
    InterWild  & 94.90 & 102.99 & 38.24 & 9.37  & 25.77 & 27.58 & 68.11 & 33.30 & 8.49 & 18.72 & 22.58 \\
    HaMeR      & 95.82 & 88.30  & 28.13 & 9.00  & 15.71 & 19.38 & 61.08 & 23.88 & 8.75 & 10.99 & 14.33 \\
    EgoForce   & 93.00 & 81.54  & 34.41 & 11.29 & 28.32 & 19.42 & 37.38 & 21.46 & 8.61 & 12.05 & 15.29 \\
    HandDGP    & 95.35 & 74.02  & 37.90 & 13.21 & 18.03 & 16.90 & 45.60 & 31.15 & 11.16 & 10.39 & 13.97 \\
    EgoHandICL & 95.77 & 58.48  & 29.05 & 9.64  & 15.25 & 15.47 & 31.21 & 22.90 & 8.65 & 7.82 & 13.81 \\
    WiLoR      & 95.01 & 57.92  & 28.62 & 9.82  & 14.82 & 15.01 & 30.85 & 22.07 & 8.78 & 7.35 & 13.25 \\
\midrule
    \textbf{CharmHand (Ours)}
    & \textbf{98.64}
    & \textbf{38.94}
    & \textbf{23.11}
    & \textbf{8.82}
    & \textbf{10.02}
    & \textbf{12.77}
    & \textbf{28.16}
    & \textbf{20.83}
    & \textbf{7.95}
    & \textbf{6.67}
    & \textbf{12.77} \\
\bottomrule
\end{tabular}%
}
\end{table*}
\subsection{Conditional Risk for Wrist Translation}
\label{sec:charm_risk}
With \((R_g,\theta,\beta)\) fixed, adjusting depth alone can degrade alignment with the image boundaries because perspective projection couples depth and lateral motion. We seek the lateral motion that minimizes the weighted change in plane residuals for a prescribed depth increment.

At $(R_g,T_g)$ we recompute the Huber weights $\bar W$ from the plane residuals and form $H=A^\top\bar W A$. Partition $H$ into lateral ($xy$) and depth ($z$) blocks. Let $q=(0,0,1)^\top$ denote the depth axis. For a unit depth increment, minimizing the squared change in the weighted plane residuals gives:
\begin{equation}
v=\arg\min_{q^\top v=1}\|\bar W^{1/2}Av\|_2^2
=\begin{bmatrix}-H_{xy,xy}^{-1}H_{xy,z}\\1\end{bmatrix},
\label{eq:charm_profile_direction}
\end{equation}
where $u=\frac{v}{\|v\|_2}$ denotes the unit correction direction. We parameterize translation as $T(s)=T_g+su$, with $s$ denoting the signed 3D displacement. The feasible interval $\mathcal I$ contains zero and enforces both the depth limits and $|s|\leq 0.20$\,m.

For each wrist-relative joint $J_k^g$ after PRR, define $\Delta_k=J_k^{\mathrm{cam,gt}}-J_k^g-T_g$, $b_k=u^\top\Delta_k$, and $d_k=\|\Delta_k-b_ku\|_2$. The camera-space MPJPE along $u$ is $E(s)=\frac{1}{21}\sum_{k=1}^{21}\sqrt{(s-b_k)^2+d_k^2}$, where each summand is the norm of an affine function of $s$, making $E$ convex. Its slope is nondecreasing and bounded by one in magnitude. We supervise the slope at 81 uniformly spaced knots $s_i$ from $-0.20$ to $0.20$\,m, using only feasible knots. Under squared loss, the population target at each feasible knot is the conditional mean slope. Appendix~\ref{app:charm_derivation} relates this quantity to the expected camera-space error.

The wrist head predicts $\hat T$ from $z$ and the midpoints and spans of the crop projected along the eight directions $d_a$ (Appendix~\ref{app:charm_support}). The risk network receives $T_g$, $\hat T$, their difference, and features describing appearance, shape, crop geometry, and support quality (Appendix~\ref{app:charm_features}). It produces 82 softmax weights $p_l$, whose cumulative sums yield nondecreasing slopes $\hat g_i=2\sum_{l=1}^{i}p_l-1$ for $i=1,\ldots,81$. Linear interpolation defines $\hat g(s)$ and hence a convex, piecewise-quadratic risk. We compute:
\begin{equation}
s^\star\in\arg\min_{s\in\mathcal I}\int_0^s\hat g(t)\,dt,
\quad T=T_g+s^\star u,
\label{eq:charm_final_risk}
\end{equation}
where $s^\star$ is a zero crossing of $\hat g(s)$ or a minimizing endpoint of $\mathcal I$, with ties broken toward zero. If the direction is unreliable or the candidate fails the geometric checks, we retain $T_g$. We use $R_g$ and the accepted $T$ in Eq.~\eqref{eq:charm_camera}. Appendix~\ref{app:charm_decision} details the decision rule and the full inference procedure.

\subsection{Training Objective and Optimization}
\label{sec:charm_training}
We freeze the hand detector and DINOv3 while jointly training all remaining modules. Appendix~\ref{app:charm_gradient} details the losses and their weights. We supervise the risk predictor using mean squared slope error over feasible knots. Risk gradients propagate through appearance features and selected boundaries via plane residuals. We detach the refined mesh, correction direction, feasible interval, and target slopes, excluding the final minimization from backpropagation (Appendix~\ref{app:charm_bridge}). To mitigate task interference, we project the AdamW displacement $d_A=\phi-\phi_{\mathrm{AdamW}}$ as:
\begin{equation}
 d^\star=\arg\min_{d:\,g_t^\top d\geq0\ \forall t}
 \tfrac12\|d-d_A\|_2^2,\quad
 \phi\leftarrow\phi-d^\star,
\end{equation}
where $g_t=\nabla_\phi\mathcal L_t$. The constraints ensure a nonpositive directional derivative for each loss along $-d^\star$. Appendix~\ref{app:charm_projection} details the dual formulation and distributed update.

\section{Experiments}
\label{sec:exp}
\subsection{Experimental Setup}
\textbf{Datasets.} We train CharmHand on 3,617 clips from ARCTIC~\citep{fan2023arctic}, H2O~\citep{kwon2021h2o}, HOT3D~\citep{banerjee2025hot3d}, OakInk2~\citep{zhan2024oakink2}, and EgoDemo Pro and Standard~\citep{lightwheel2026egosuite}. We evaluate on all 642 test clips across six in-domain subsets (Table~\ref{tab:egohandbench-single-frame}). We further evaluate zero-shot generalization on Gen-HumanEgo~\cite{genrobot2026genhumanego} (Table~\ref{tab:charmhand-gen-humanego}).
Appendix~\ref{app:charm_splits} provides further details of datasets.

\textbf{Baselines.}
We compare CharmHand with seven single-frame hand reconstruction methods, including WildHands~\citep{prakash20243d}, InterWild~\citep{moon2023bringing}, HaMeR~\citep{pavlakos2024reconstructing}, EgoForce~\citep{millerdurai2026egoforce}, HandDGP~\citep{valassakis2024handdgp}, EgoHandICL~\citep{xie2026egohandicl}, and WiLoR~\citep{potamias2025wilor}. For a fair comparison, we retrain and evaluate all baselines under the same protocol as CharmHand.

\textbf{Metrics.} We measure 3D joint errors (mm) in camera space (CS-MPJPE), relative to the wrist (MPJPE), and after Procrustes alignment (PA-MPJPE). We also report detection F1 (\%), 2D reprojection error (px), and temporal jitter (mm/frame$^2$). For missed hands, CS-MPJPE, MPJPE, and 2D use MANO mean hand with its wrist at 0.5\,m depth on the image-center ray. The PA-MPJPE penalty is the root-mean-square distance of ground-truth joints from their centroid. Unpenalized baseline scores use hands detected by all methods. Appendices~\ref{app:charm_eval} and~\ref{app:charm_train} provide further details on evaluation metrics and implementation, respectively.
\begin{figure*}[t]
    \centering
    \includegraphics[width=\textwidth]{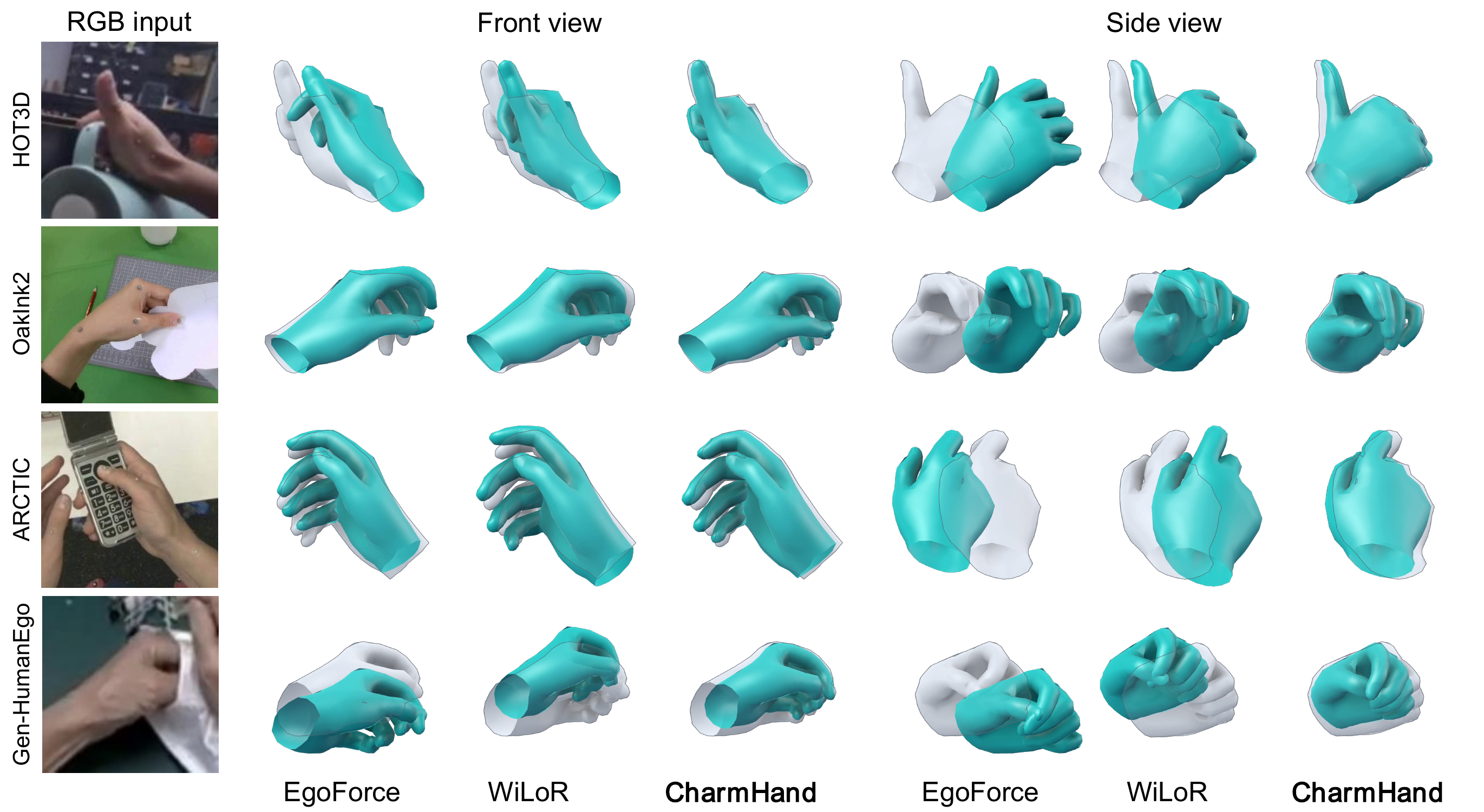}
    \caption{\textbf{Qualitative comparison in camera space.} We show challenging examples of occlusion, complex articulation, and hand--object interactions across three in-domain datasets and one in-the-wild dataset. Front and side views overlay predicted meshes (teal) on ground-truth MANO meshes (gray). CharmHand achieves the closest alignment across all shown examples.}
    \label{fig:qualitative_comparison}
\end{figure*}

\subsection{Main Experimental Results and Analysis}
\label{sec:main_results}
As shown in Table~\ref{tab:egohandbench-single-frame}, CharmHand consistently outperforms all baselines under both evaluation protocols.
The improvement in articulated pose estimation is consistent with RGT exploiting visible, kinematically related regions to recover
occluded joint rotations. The larger gains in camera space highlight the complementary roles of regional support planes and profiled rotation refinement in resolving rotation--translation ambiguity. To assess generalization, we evaluate CharmHand on the in-the-wild Gen-HumanEgo dataset, where it consistently outperforms all baselines (Table~\ref{tab:charmhand-gen-humanego}). This generalization stem from grounding wrist localization in image-specific geometric constraints and minimizing convex conditional risk along a geometrically derived correction direction. CharmHand also achieves the lowest jitter despite processing each frame independently, demonstrating temporal consistency without
explicit temporal modeling.

\subsection{Qualitative Comparison}
\label{sec:qualitative_comparison}
As shown in Fig.~\ref{fig:qualitative_comparison}, CharmHand better recovers occluded fingers using evidence from kinematically related regions. In ARCTIC, side views reveal opposite depth errors in EgoForce and WiLoR despite plausible frontal reconstructions. CharmHand more closely matches ground truth in both views, highlighting the effectiveness of anatomical region modeling. Appendix~\ref{app:mqr} provides more qualitative results.
\begin{table}[t]
\caption{\textbf{Ablation of the region-guided Transformer.} Starting from a standard Transformer (Std.), we progressively introduce regional guidance (Reg.), visibility (Vis.), and kinematic cross-attention (KC). KS denotes kinematic self-attention. WR and PA evaluate initial pose. The remaining rows report CS-MPJPE at successive stages, with Gen-CS evaluated on Gen-HumanEgo. }
\label{tab:rgt_ablation}
\centering
\resizebox{\linewidth}{!}{%
\begin{tabular}{lcccccc}
\toprule
Metric & Std. & +Reg. & +Vis. & +KC & KS only & \textbf{Full (Ours)} \\
\midrule
WR$\downarrow$     & 17.14 & 16.58 & 16.02 & 15.33 & 16.11 & \textbf{13.63} \\
PA$\downarrow$     & 6.53 & 6.20 & 6.15 & 5.97 & 6.14 & \textbf{5.72} \\
\midrule
Direct$\downarrow$ & 35.09 & 34.31 & 33.88 & 31.05 & 32.55 & \textbf{29.44} \\
SPTS$\downarrow$   & 34.70 & 33.02 & 31.75 & 29.99 & 31.18 & \textbf{28.14} \\
+PRR$\downarrow$   & 29.92 & 29.54 & 28.62 & 28.07 & 28.49 & \textbf{27.92} \\
+Risk$\downarrow$  & 27.10 & 26.82 & 26.54 & 26.00 & 26.63 & \textbf{25.55} \\
\midrule
Gen-CS$\downarrow$ & 44.67 & 44.06 & 43.60 & 41.58 & 42.25 & \textbf{38.94} \\
\bottomrule
\end{tabular}%
}
\end{table}
\subsection{Ablation Studies}
\label{sec:ablation}
\textbf{Anatomical region modeling.}
As shown in Table~\ref{tab:rgt_ablation}, regional guidance improves initial pose estimation by linking rotation queries to anatomically relevant evidence, with further gains from visibility weighting. Kinematic cross-attention exploits neighboring regions, while self-attention models dependencies among joint rotations. Their combination achieves the lowest errors across all metrics, highlighting their complementarity. The larger relative gain in CS-MPJPE on Gen-HumanEgo suggests that anatomical priors enhance cross-domain generalization.
\begin{table}[t]
\caption{\textbf{Quantitative ablation of support-plane translation and profiled rotation refinement.}
All variants share detections, initial pose, and shape, with risk correction disabled. Direct regresses wrist translation, while SPTS estimates it from support planes. Both unprofiled refinement (Unprof.) and PRR start from SPTS and perform up to two rotation updates, re-solving translation at each trial. Only PRR accounts for the dependence of translation on rotation in the Jacobian. All metrics include miss penalties.}
\label{tab:geometry_ablation}
\centering
\resizebox{\linewidth}{!}{%
\begin{tabular}{lcccccc}
\toprule
 & \multicolumn{3}{c}{In-domain}
 & \multicolumn{3}{c}{In-the-wild} \\
\cmidrule(lr){2-4}\cmidrule(l){5-7}
Method
 & CS$\downarrow$ & WR$\downarrow$ & 2D$\downarrow$
 & CS$\downarrow$ & WR$\downarrow$ & 2D$\downarrow$ \\
\midrule
Direct
 & 29.44 & 13.63 & 10.10
 & 45.38 & 26.66 & 13.55 \\
SPTS
 & 28.14 & 13.74 & \phantom{0}7.21
 & 42.77 & 26.61 & 10.50 \\
SPTS + Unprof.
 & 27.95 & 12.68 & \phantom{0}6.94
 & 41.40 & 25.24 & 10.28 \\
\midrule
\textbf{SPTS + PRR (Ours)}
 & \textbf{27.92} & \textbf{11.57} & \phantom{0}\textbf{6.75}
 & \textbf{40.09} & \textbf{23.10} & \textbf{10.00} \\
\bottomrule
\end{tabular}%
}
\end{table}

\textbf{Geometric alignment.}
As shown in Table~\ref{tab:geometry_ablation}, SPTS reduces camera-space and reprojection errors across both domains, demonstrating the effectiveness of regional boundaries for wrist localization. Both refiners further improve accuracy, with PRR achieving lower errors by projecting out boundary displacements attributable to translation. Its larger gains on Gen-HumanEgo suggest that modeling rotation--translation coupling improves refinement under domain shift.

\textbf{Conditional risk correction.}
As shown in Table~\ref{tab:risk_ablation}, the support-plane direction improves camera-space and reprojection accuracy over the viewing ray by minimizing geometric sensitivity to translation corrections. Slope prediction reduces Harm over direct regression, while monotonicity further reduces Harm and ensures convexity. Joint training achieves the lowest CS-MPJPE and Harm in both domains, highlighting the benefits of integrating geometry with conditional risk minimization.
\begin{table}[t]
\caption{\textbf{Correction direction and conditional risk parameterization.}
Variants 1--4 share frozen upstream predictions and PRR estimates. Ray and Profile denote the viewing ray and support-plane direction, respectively. Direct predicts displacement, while Free and Mono. predict unconstrained and nondecreasing risk slopes, respectively. The last two rows report joint training results. Harm (mm) measures the mean positive increase in penalized CS error relative to PRR (-) over all visible ground-truth hands.}
\label{tab:risk_ablation}
\centering
\resizebox{\linewidth}{!}{%
\begin{tabular}{lcccccc}
\toprule
 & \multicolumn{3}{c}{In-domain}
 & \multicolumn{3}{c}{In-the-wild} \\
\cmidrule(lr){2-4}\cmidrule(l){5-7}
Correction
 & CS$\downarrow$ & 2D$\downarrow$ & Harm$\downarrow$
 & CS$\downarrow$ & 2D$\downarrow$ & Harm$\downarrow$ \\
\midrule
Ray + Mono.
& 26.13 & 6.76 & 2.11 & 39.83 & 10.25 & 3.46 \\
Profile + Direct
 & 25.96 & 6.75 & 1.93 & 39.48 & 10.04 & 3.04 \\
Profile + Free
  & 25.85 & \textbf{6.74} & 1.55 & 39.30 & \textbf{10.03} & 2.62 \\
Profile + Mono. 
  & 25.76 & \textbf{6.74} & 1.43 & 39.12 & 10.04 & 2.46 \\
\midrule
PRR only
 & 27.92 & 6.75 & - & 40.09 & 10.00 & - \\
\textbf{PRR + Risk (Ours)}
 & \textbf{25.55} & \textbf{6.74} & \textbf{1.33} & \textbf{38.94} & 10.02 & \textbf{2.21} \\
\bottomrule
\end{tabular}%
}
\end{table}
\begin{table}[t]
\caption{\textbf{Effect of conditional risk correction across test subsets.}
PRR and +Risk report CS-MPJPE (mm) before and after risk correction, respectively. $\Delta$CS denotes the error reduction. We estimate 95\% confidence intervals (CI) using 5,000 paired clip-level bootstrap samples stratified by subset.}
\label{tab:risk_paired}
\centering
\resizebox{\linewidth}{!}{%
\begin{tabular}{lcccc}
\toprule
Test subset
 & PRR$\downarrow$
 & +Risk$\downarrow$
 & $\Delta$CS$\uparrow$
 & 95\% CI \\
\midrule
ARCTIC
 & 48.99 & 43.93 & 5.06
 & $[\phantom{-}3.72,\,6.50]$ \\
H2O
 & 12.78 & 11.61 & 1.17
 & $[\phantom{-}0.90,\,1.46]$ \\
HOT3D
 & 28.94 & 25.90 & 3.04
 & $[\phantom{-}2.45,\,3.54]$ \\
OakInk2
 & 28.30 & 25.80 & 2.50
 & $[\phantom{-}2.22,\,2.78]$ \\
EgoDemo Pro
 & 24.80 & 23.11 & 1.69
 & $[\phantom{-}1.22,\,2.15]$ \\
EgoDemo Standard
 & 23.71 & 22.93 & 0.78
 & $[-0.18,\,1.77]$ \\
\midrule
\textbf{In-domain}
 & \textbf{27.92} & \textbf{25.55} & \textbf{2.37}
 & $[\phantom{-}2.07,\,2.70]$ \\
\midrule
\textbf{In-the-wild}
 & \textbf{40.09} & \textbf{38.94} & \textbf{1.15}
 & $[\phantom{-}0.32,\,2.04]$ \\
\bottomrule
\end{tabular}%
}
\end{table}

\textbf{Effect of conditional risk minimization.}
As shown in Table~\ref{tab:risk_paired}, conditional risk minimization consistently reduces average CS-MPJPE across all seven test subsets, with the largest gains on ARCTIC and HOT3D. The 95\% paired bootstrap confidence intervals exclude zero for the in-domain average and all individual subsets except EgoDemo Standard. Since risk correction preserves the refined pose and shape, these improvements highlight its effectiveness in resolving residual wrist translation ambiguity after geometric refinement, even under domain shift.
\begin{table}[t]
\caption{\textbf{Inference efficiency.} We evaluate all methods on 113 RGB frames ($480\times480$) sampled from HOT3D~\citep{banerjee2025hot3d} test clips using two 5090 GPUs. FPS denotes frames per second and Mem. denotes peak GPU memory
allocation (MiB). }
\label{tab:charmhand_efficiency}
\centering
\resizebox{\linewidth}{!}{%
\begin{tabular}{lcc lcc}
\toprule
Method & FPS$\uparrow$ & Mem.$\downarrow$
& Method & FPS$\uparrow$ & Mem.$\downarrow$ \\
\midrule
WildHands & 19.9 & 982
& HandDGP & \textbf{60.2} & \textbf{384} \\
InterWild & 22.2 & 830
& EgoHandICL & 1.6 & 34130 \\
HaMeR & 23.0 & 2767
& WiLoR & 22.3 & 2664 \\
EgoForce & 16.8 & 1674
& \textbf{CharmHand (Ours)} & 25.6 & 799 \\
\bottomrule
\end{tabular}%
}
\end{table}

\begin{figure}[t]
\centering
\includegraphics[width=\linewidth]{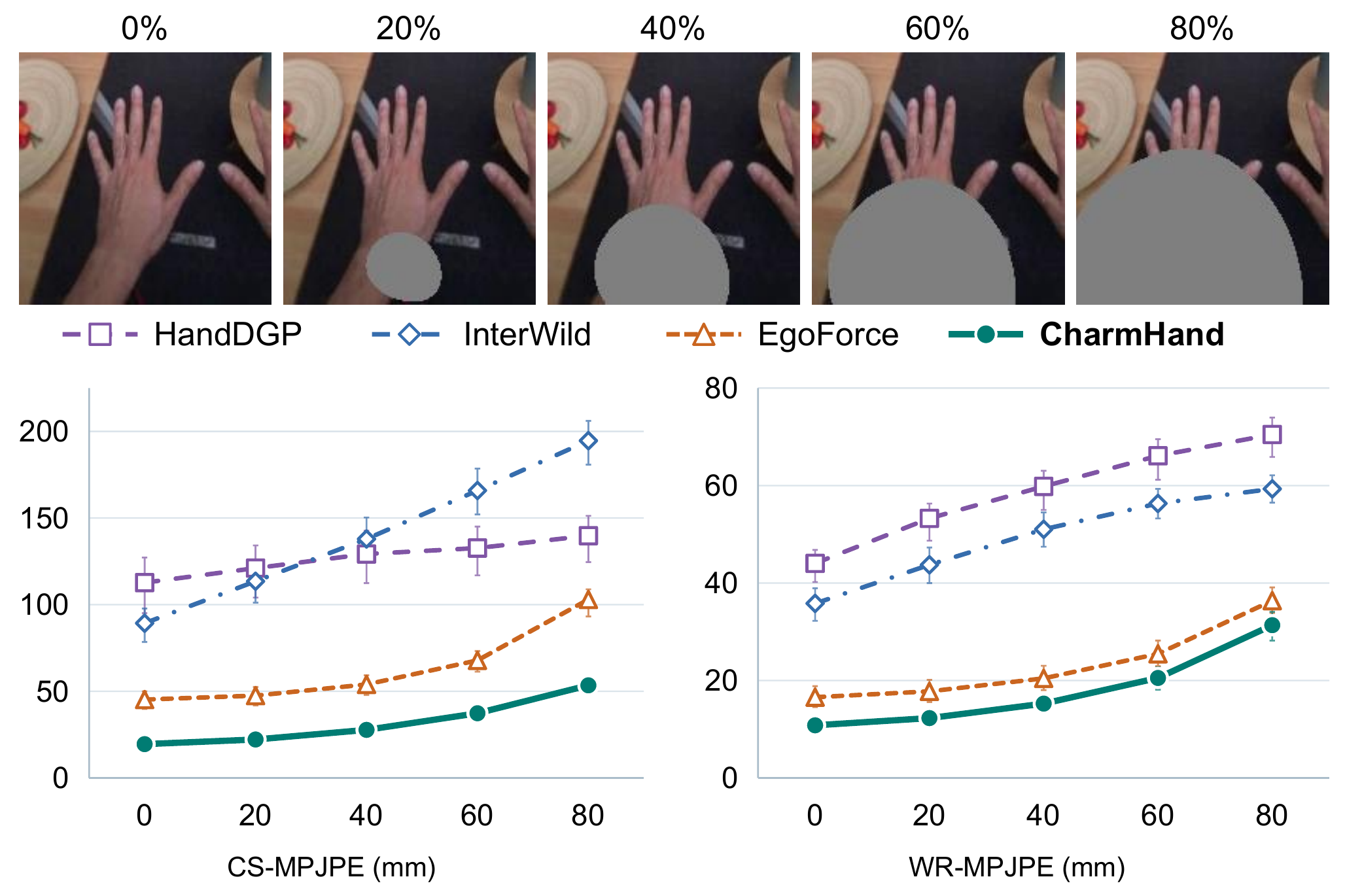}
\caption{\textbf{Robustness to occlusion.} We evaluate CharmHand and three keypoint-based baselines on 41,857 hand instances from 29 HOT3D test clips. Before cropping, identical nested gray masks cover 0\%, 20\%, 40\%, 60\%, or 80\% of each projected MANO hand silhouette. All levels and methods share the same hand instances with penalties for invalid predictions.}
\label{fig:hot3d_occlusion}
\end{figure}

\textbf{Inference efficiency.} 
As shown in Table~\ref{tab:charmhand_efficiency}, CharmHand ranks second only to HandDGP in both throughput and memory efficiency. Combined with its leading reconstruction accuracy, these results demonstrate a favorable balance between accuracy and computational efficiency.

\textbf{Robustness to occlusion.}
As shown in Fig.~\ref{fig:hot3d_occlusion}, CharmHand outperforms all evaluated keypoint-based methods in both CS-MPJPE and WR-MPJPE across all occlusion levels, suggesting that anatomical regions provide more reliable localization cues under occlusion than predicted keypoints.

\section{Conclusion}
\label{sec:conclusion}
In this paper, we presented CharmHand, a monocular framework that unifies hand pose estimation and metric camera-space alignment through anatomical region modeling. Visible regions guide the articulation of occluded neighbors, while their projected boundaries constrain global hand position. Our support-plane formulation eliminates translation from rotation refinement via variable projection. By learning a monotone risk derivative along a geometrically constrained direction, we further reduce residual translation correction to one-dimensional convex optimization. CharmHand achieves state-of-the-art accuracy among the evaluated single-frame methods and generalizes effectively to unseen environments. These results establish anatomical region modeling as an effective paradigm for monocular camera-space hand reconstruction. 

\textbf{Limitations and future work.}
CharmHand reconstructs hands from single frames without temporal modeling. Future work will explore temporal aggregation to improve reconstruction accuracy and temporal consistency.

\newpage
\nocite{*}

\bibliography{example_paper}

@article{romero2022embodied,
  title={Embodied hands: Modeling and capturing hands and bodies together},
  author={Romero, Javier and Tzionas, Dimitrios and Black, Michael J},
  journal={arXiv preprint arXiv:2201.02610},
  year={2022}
}

@article{simeoni2025dinov3,
  title={Dinov3},
  author={Sim{\'e}oni, Oriane and Vo, Huy V and Seitzer, Maximilian and Baldassarre, Federico and Oquab, Maxime and Jose, Cijo and Khalidov, Vasil and Szafraniec, Marc and Yi, Seungeun and Ramamonjisoa, Micha{\"e}l and others},
  journal={arXiv preprint arXiv:2508.10104},
  year={2025}
}

@inproceedings{varghese2024yolov8,
  title={Yolov8: A novel object detection algorithm with enhanced performance and robustness},
  author={Varghese, Rejin and Sambath, M},
  booktitle={2024 International conference on advances in data engineering and intelligent computing systems (ADICS)},
  pages={1--6},
  year={2024},
  organization={IEEE}
}

@article{golub1973differentiation,
  title={The differentiation of pseudo-inverses and nonlinear least squares problems whose variables separate},
  author={Golub, Gene H and Pereyra, Victor},
  journal={SIAM Journal on numerical analysis},
  volume={10},
  number={2},
  pages={413--432},
  year={1973},
  publisher={SIAM}
}

@inproceedings{zimmermann2019freihand,
  title={Freihand: A dataset for markerless capture of hand pose and shape from single rgb images},
  author={Zimmermann, Christian and Ceylan, Duygu and Yang, Jimei and Russell, Bryan and Argus, Max and Brox, Thomas},
  booktitle={Proceedings of the IEEE/CVF international conference on computer vision},
  pages={813--822},
  year={2019}
}

@inproceedings{moon2020interhand2,
  title={Interhand2. 6m: A dataset and baseline for 3d interacting hand pose estimation from a single rgb image},
  author={Moon, Gyeongsik and Yu, Shoou-I and Wen, He and Shiratori, Takaaki and Lee, Kyoung Mu},
  booktitle={European Conference on Computer Vision},
  pages={548--564},
  year={2020},
  organization={Springer}
}

@inproceedings{banerjee2025hot3d,
  title={Hot3d: Hand and object tracking in 3d from egocentric multi-view videos},
  author={Banerjee, Prithviraj and Shkodrani, Sindi and Moulon, Pierre and Hampali, Shreyas and Han, Shangchen and Zhang, Fan and Zhang, Linguang and Fountain, Jade and Miller, Edward and Basol, Selen and others},
  booktitle={2025 IEEE/CVF Conference on Computer Vision and Pattern Recognition (CVPR)},
  pages={7061--7071},
  year={2025},
  organization={IEEE}
}

@inproceedings{pavlakos2024reconstructing,
  title={Reconstructing hands in 3d with transformers},
  author={Pavlakos, Georgios and Shan, Dandan and Radosavovic, Ilija and Kanazawa, Angjoo and Fouhey, David and Malik, Jitendra},
  booktitle={2024 IEEE/CVF Conference on Computer Vision and Pattern Recognition (CVPR)},
  pages={9826--9836},
  year={2024},
  organization={IEEE}
}

@article{cao2026fast,
  title={Fast and Accurate Hand Estimation in Pixels, Interaction and World Space},
  author={Cao, Jinkun},
  journal={arXiv preprint arXiv:2611.07711},
  year={2026}
}

@inproceedings{valassakis2024handdgp,
  title={Handdgp: Camera-space hand mesh prediction with differentiable global positioning},
  author={Valassakis, Eugene and Garcia-Hernando, Guillermo},
  booktitle={European Conference on Computer Vision},
  pages={479--496},
  year={2024},
  organization={Springer}
}

@article{millerdurai2026egoforce,
  title={EgoForce: Forearm-Guided Camera-Space 3D Hand Pose from a Monocular Egocentric Camera},
  author={Millerdurai, Christen and Wang, Shaoxiang and Xie, Yaxu and Golyanik, Vladislav and Stricker, Didier and Pagani, Alain},
  journal={arXiv preprint arXiv:2605.12498},
  year={2026}
}

@inproceedings{potamias2025wilor,
  title={Wilor: End-to-end 3d hand localization and reconstruction in-the-wild},
  author={Potamias, Rolandos Alexandros and Zhang, Jinglei and Deng, Jiankang and Zafeiriou, Stefanos},
  booktitle={2025 IEEE/CVF Conference on Computer Vision and Pattern Recognition (CVPR)},
  pages={12242--12254},
  year={2025},
  organization={IEEE}
}

@inproceedings{ge20193d,
  title={3d hand shape and pose estimation from a single rgb image},
  author={Ge, Liuhao and Ren, Zhou and Li, Yuncheng and Xue, Zehao and Wang, Yingying and Cai, Jianfei and Yuan, Junsong},
  booktitle={2019 IEEE/CVF Conference on Computer Vision and Pattern Recognition (CVPR)},
  pages={10825--10834},
  year={2019},
  organization={IEEE}
}

@inproceedings{lin2025m3dhmr,
  title={M3DHMR: Monocular 3D Hand Mesh Recovery},
  author={Lin, Yihong and Wu, Xianjia and Wang, Xilai and Hu, Jianqiao and Lei, Songju and Li, Xiandong and Kang, Wenxiong},
  booktitle={2025 IEEE International Joint Conference on Biometrics (IJCB)},
  pages={1--9},
  year={2025},
  organization={IEEE}
}

@inproceedings{lin2021end,
  title={End-to-end human pose and mesh reconstruction with transformers},
  author={Lin, Kevin and Wang, Lijuan and Liu, Zicheng},
  booktitle={2021 IEEE/CVF conference on computer vision and pattern recognition (CVPR)},
  pages={1954--1963},
  year={2021},
  organization={IEEE}
}

@inproceedings{chen2025handos,
  title={HandOS: 3D hand reconstruction in one stage},
  author={Chen, Xingyu and Song, Zhuheng and Jiang, Xiaoke and Hu, Yaoqing and Yu, Junzhi and Zhang, Lei},
  booktitle={2025 IEEE/CVF Conference on Computer Vision and Pattern Recognition (CVPR)},
  pages={17304--17314},
  year={2025},
  organization={IEEE}
}

@inproceedings{saleem2025maskhand,
  title={MaskHand: Generative masked modeling for robust hand mesh reconstruction in the wild},
  author={Saleem, Muhammad Usama and Pinyoanuntapong, Ekkasit and Patel, Mayur Jagdishbhai and Xue, Hongfei and Helmy, Ahmed and Das, Srijan and Wang, Pu},
  booktitle={2025 IEEE/CVF International Conference on Computer Vision (ICCV)},
  pages={8372--8383},
  year={2025},
  organization={IEEE}
}

@inproceedings{han20262d,
  title={From 2D Alignment to 3D Plausibility: Unifying Heterogeneous 2D Priors and Penetration-Free Diffusion for Occlusion-Robust Two-Hand Reconstruction},
  author={Han, Gaoge and Cheng, Yongkang and Chen, Zhe and Huang, Shaoli and Liu, Tongliang},
  booktitle={Proceedings of the IEEE/CVF Conference on Computer Vision and Pattern Recognition},
  pages={42800--42809},
  year={2026}
}

@inproceedings{kocabas2021pare,
  title={PARE: Part attention regressor for 3D human body estimation},
  author={Kocabas, Muhammed and Huang, Chun-Hao P and Hilliges, Otmar and Black, Michael J},
  booktitle={2021 IEEE/CVF International Conference on Computer Vision (ICCV)},
  pages={11107--11117},
  year={2021},
  organization={IEEE}
}

@inproceedings{park2022handoccnet,
  title={Handoccnet: Occlusion-robust 3d hand mesh estimation network},
  author={Park, JoonKyu and Oh, Yeonguk and Moon, Gyeongsik and Choi, Hongsuk and Lee, Kyoung Mu},
  booktitle={2022 IEEE/CVF Conference on Computer Vision and Pattern Recognition (CVPR)},
  pages={1486--1495},
  year={2022},
  organization={IEEE}
}

@inproceedings{wang2023handgcat,
  title={Handgcat: Occlusion-robust 3d hand mesh reconstruction from monocular images},
  author={Wang, Shuaibing and Wang, Shunli and Yang, Dingkang and Li, Mingcheng and Qian, Ziyun and Su, Liuzhen and Zhang, Lihua},
  booktitle={2023 IEEE International Conference on Multimedia and Expo (ICME)},
  pages={2495--2500},
  year={2023},
  organization={IEEE}
}

@inproceedings{zhang2025hawor,
  title={Hawor: World-space hand motion reconstruction from egocentric videos},
  author={Zhang, Jinglei and Deng, Jiankang and Ma, Chao and Potamias, Rolandos Alexandros},
  booktitle={2025 IEEE/CVF Conference on Computer Vision and Pattern Recognition (CVPR)},
  pages={1805--1815},
  year={2025},
  organization={IEEE}
}

@article{suzuki2026dewhand,
  title={DewHand: Direct Metric World-Space Hand Motion Reconstruction from Egocentric Videos},
  author={Suzuki, Naru and Ikehata, Satoshi and Ohkawa, Takehiko and Sato, Yoichi and Kurita, Shuhei},
  journal={arXiv preprint arXiv:2610.29936},
  year={2026}
}

@article{wang2026vidihand2,
  title={ViDiHand2: Unifying Video Diffusion Priors and Hand Geometry for 3D Hand Motion Reconstruction in the Wild},
  author={Wang, Yuxi and Liu, Yufei and Jin, Chengkai and Chen, Qingyue and Ouyang, Wenqi and Wei, Tianyi and Ren, Kerui and Huang, Siyuan and Shen, Zhiqi and Li, Hongsheng and others},
  journal={arXiv preprint arXiv:2611.30597},
  year={2026}
}

@article{hampali2021ho,
  title={Ho-3d\_v3: Improving the accuracy of hand-object annotations of the ho-3d dataset},
  author={Hampali, Shreyas and Sarkar, Sayan Deb and Lepetit, Vincent},
  journal={arXiv preprint arXiv:2107.00887},
  year={2021}
}

@inproceedings{zhan2024oakink2,
  title={Oakink2: A dataset of bimanual hands-object manipulation in complex task completion},
  author={Zhan, Xinyu and Yang, Lixin and Zhao, Yifei and Mao, Kangrui and Xu, Hanlin and Lin, Zenan and Li, Kailin and Lu, Cewu},
  booktitle={2024 IEEE/CVF Conference on Computer Vision and Pattern Recognition (CVPR)},
  pages={445--456},
  year={2024},
  organization={IEEE}
}

@inproceedings{fan2023arctic,
  title={ARCTIC: A dataset for dexterous bimanual hand-object manipulation},
  author={Fan, Zicong and Taheri, Omid and Tzionas, Dimitrios and Kocabas, Muhammed and Kaufmann, Manuel and Black, Michael J and Hilliges, Otmar},
  booktitle={2023 IEEE/CVF Conference on Computer Vision and Pattern Recognition (CVPR)},
  pages={12943--12954},
  year={2023},
  organization={IEEE}
}

@article{xie2026egohandicl,
  title={EgoHandICL: Egocentric 3D Hand Reconstruction with In-Context Learning},
  author={Xie, Binzhu and Qiu, Shi and Zhang, Sicheng and Wang, Yinqiao and Xu, Hao and Naseer, Muzammal and Fu, Chi-Wing and Heng, Pheng-Ann},
  journal={arXiv preprint arXiv:2601.19850},
  year={2026}
}

@inproceedings{moon2023bringing,
  title={Bringing inputs to shared domains for 3D interacting hands recovery in the wild},
  author={Moon, Gyeongsik},
  booktitle={2023 IEEE/CVF Conference on Computer Vision and Pattern Recognition (CVPR)},
  pages={17028--17037},
  year={2023},
  organization={IEEE}
}

@inproceedings{prakash20243d,
  title={3d hand pose estimation in everyday egocentric images},
  author={Prakash, Aditya and Tu, Ruisen and Chang, Matthew and Gupta, Saurabh},
  booktitle={European Conference on Computer Vision},
  pages={183--202},
  year={2024},
  organization={Springer}
}

@inproceedings{kwon2021h2o,
  title={H2o: Two hands manipulating objects for first person interaction recognition},
  author={Kwon, Taein and Tekin, Bugra and St{\"u}hmer, Jan and Bogo, Federica and Pollefeys, Marc},
  booktitle={2021 IEEE/CVF International Conference on Computer Vision (ICCV)},
  pages={10118--10128},
  year={2021},
  organization={IEEE}
}

@misc{lightwheel2026egosuite,
  author       = {{Lightwheel}},
  title        = {{EgoSuite-Open100K: A Fully Annotated Open Egocentric Human Dataset}},
  year         = {2026},
  month        = aug,
  howpublished = {\url{https://huggingface.co/collections/LightwheelAI/egosuite-open100k}},
  note         = {Dataset}
}

@misc{genrobot2026genhumanego,
  author       = {{GenRobot}},
  title        = {{Gen-HumanEgo}},
  year         = {2026},
  howpublished = {\url{https://huggingface.co/datasets/genrobot2025/Gen-HumanEgo}},
  note         = {Egocentric human demonstration dataset}
}

@inproceedings{carion2026sam,
  title={Sam 3: Segment anything with concepts},
  author={Carion, Nicolas and Gustafson, Laura and Hu, Yuan-Ting and Debnath, Shoubhik and Hu, Ronghang and Suris Coll-Vinent, Didac and Ryali, Chaitanya and Alwala, Kalyan Vasudev and Khedr, Haitham and Huang, Andrew and others},
  booktitle={International conference on learning representations},
  volume={2026},
  pages={138846--138923},
  year={2026}
}

@inproceedings{ravi2025sam,
  title={Sam 2: Segment anything in images and videos},
  author={Ravi, Nikhila and Gabeur, Valentin and Hu, Yuan-Ting and Hu, Ronghang and Ryali, Chaitanya and Ma, Tengyu and Khedr, Haitham and R{\"a}dle, Roman and Rolland, Chloe and Gustafson, Laura and others},
  booktitle={International Conference on Learning Representations},
  volume={2025},
  pages={28085--28128},
  year={2025}
}
\bibliographystyle{icml2027}

%%%%%%%%%%%%%%%%%%%%%%%%%%%%%%%%%%%%%%%%%%%%%%%%%%%%%%%%%%%%%%%%%%%%%%%%%%%%%%%
%%%%%%%%%%%%%%%%%%%%%%%%%%%%%%%%%%%%%%%%%%%%%%%%%%%%%%%%%%%%%%%%%%%%%%%%%%%%%%%
% APPENDIX
%%%%%%%%%%%%%%%%%%%%%%%%%%%%%%%%%%%%%%%%%%%%%%%%%%%%%%%%%%%%%%%%%%%%%%%%%%%%%%%
%%%%%%%%%%%%%%%%%%%%%%%%%%%%%%%%%%%%%%%%%%%%%%%%%%%%%%%%%%%%%%%%%%%%%%%%%%%%%%%
\newpage
\appendix
\onecolumn
\input{Appendix_Contents}
\section{Method Details}
\label{app:charmhand}
We give the method details below. Appendices~\ref{app:charm_geometry} and~\ref{app:charm_derivation} derive the geometric updates and the conditional risk. Appendix~\ref{app:charm_gradient} specifies the training objective. Appendix~\ref{app:charm_splits} describe the data and evaluation protocol.

\subsection{Preliminaries}
\label{app:charm_crops}

\textbf{Hand detection.}
We use a pretrained YOLOv8m-seg~\cite{varghese2024yolov8} detector initialized from a hand pose detector to jointly predict hand bounding boxes and handedness. Training employs a cosine learning rate schedule, with horizontal flipping disabled to preserve handedness. We freeze the detector throughout reconstruction training and evaluation, using only its bounding boxes, confidence scores, and handedness predictions for hand cropping. At inference, the detector processes the full image at a nominal input size with a confidence threshold of $0.10$. We retain the highest-scoring detection for each available hand side. 

\textbf{Canonicalization.}
For image width $W_{\rm img}$, a left-hand crop uses the pixel transformation $x\mapsto W_{\rm img}-1-x$. In homogeneous image coordinates, let $F_{\rm img}$ represent this reflection and let $C$ map the reflected image to the crop. Then $H_{\rm crop}=CF_{\rm img}$ and $K_c=CF_{\rm img}KS$, with $S=\operatorname{diag}(-1,1,1)$. The two reflections preserve the sign of the horizontal focal length and move the principal point to $(W_{\rm img}-1-c_x,c_y)$ before cropping. For a right hand both reflections are identities. The two camera matrices in Sections~\ref{sec:region_encoder} and~\ref{sec:support_plane_solver} refer to different coordinate frames.  For a point $Y$ in the original camera frame, the corresponding canonical point is $Y_c=SY$. Since $S^2=I_3$, its homogeneous crop pixel satisfies:
\begin{equation}
 \widetilde p_c \sim H_{\rm crop} K Y
 = K_{\rm crop}Y = K_c Y_c,\quad
 K_c=K_{\rm crop} S .
 \label{eq:app_camera_frames}
\end{equation}

For both sides we decode an uncentered hand with the right-hand MANO model. We mirror the geometry for a left hand and then add the annotated camera translation. The wrist joint of this placed hand gives $T^{\rm gt}$. The annotation translation alone can differ from the wrist because the decoded root need not be at the model origin. For a left-hand training target, we reflect the entire scene, including the other hand, before producing the crop and supervision. At inference we map points back by $S$ and rotations by $Q\mapsto SQS$, which preserves membership in $SO(3)$. The final mesh has 778 vertices. The 21 output joints consist of the 16 MANO joints and five fingertip vertices. 

\subsection{Network Details}
\label{app:charm_fusion}
We scale RGB values to $[0,1]$ and normalize them with channel means $(0.485,0.456,0.406)$ and standard deviations $(0.229,0.224,0.225)$. The frozen DINOv3 ViT-L/16 has 24 blocks and supplies 400 patch tokens. A trainable patch adapter applies layer normalization, a linear map, GELU, and a second linear map. The region encoder normalizes its output and projects each patch to 384 channels. Table~\ref{tab:charm_network} gives the dimensions for one hand.

\begin{table}[htbp]
\centering
\caption{Network dimensions and parameter counts. The detector and the fixed MANO layer are excluded.}
\label{tab:charm_network}
\small
\begin{tabular}{@{}llr@{}}
\toprule
Module & Dimensions & Parameters \\
\midrule
DINOv3 (frozen) & $400\times1{,}024$ & 303,079,424\\
\midrule
Patch adapter & $1{,}024\to1{,}280\to1{,}280$ per patch & 2,953,728\\
Region encoder and RGT & 16 queries, six blocks, width 384, eight heads & 15,470,877\\
Global and regional fusion & One query, 16 tokens, 384 channels & 887,424\\
Shape head & $384\to192\to10$ & 76,618\\
Support head & $825\to384\to384\to40$ per region & 483,354\\
Wrist head & $400\to384\to384\to3$ & 303,779\\
Risk head & $1{,}470\to128\to84$ with 82 active logits & 202,064\\
\midrule
\multicolumn{2}{l}{Total trainable parameters} & 20,377,844\\
\bottomrule
\end{tabular}
\end{table}

\textbf{Regional moments.}
For a patch $p$ with center $x_p=(x_{p1},x_{p2})^\top$ in the unit square, define:
\begin{equation}
 m_r^P=\sum_p P_{r,p},\quad
 \omega_{rp}=\frac{P_{r,p}}{\max(m_r^P,10^{-6})},\quad
 \mu_r=\sum_p\omega_{rp}x_p,\quad
 \Sigma_r=\sum_p\omega_{rp}(x_p-\mu_r)(x_p-\mu_r)^\top .
\end{equation}

We obtain the 384-dimensional descriptor $f_r$ by applying a linear map to the following 1,152-dimensional vector:
\begin{equation}
 \left[\sum_p\omega_{rp}F_p,\quad
       \sum_p\omega_{rp}(2x_{p1}-1)F_p,\quad
       \sum_p\omega_{rp}(2x_{p2}-1)F_p\right] .
\end{equation}

The eight statistics are $m_r^P/400$, the two coordinates of $\mu_r$, the three distinct entries of $\Sigma_r$, $\max_p P_{r,p}$, and $-\sum_p\omega_{rp}\log(\max(\omega_{rp},10^{-12}))/\log 400$. We concatenate these with $f_r$ and $\bar F$ and apply a $776\to128\to1$ MLP with a GELU hidden activation to predict $\ell_r$.

\textbf{Confidence for fusion.}
A uniform response over the 17 classes provides little evidence for any individual region. We set $\delta=1/17+10^{-6}$ and define the region-specific fusion confidence as:
\begin{equation}
  \gamma_r=v_r\,\operatorname{clip}\!\left(
  \frac{\max_p P_{r,p}-\delta}{1-\delta},0,1\right),
\end{equation}
where $v_r$ denotes the predicted regional visibility and $\max_p P_{r,p}$ is the peak regional response across patches. The appearance component of $U_r$ is $\gamma_r f_r+(1-\gamma_r)m_r$, where $m_r$ is a learned embedding for missing evidence. We concatenate this component
with a 64-dimensional embedding of the eight spatial statistics scaled by $\gamma_r$, a 32-dimensional region identity embedding,
and a 32-dimensional embedding of $\gamma_r$. A linear projection followed by layer normalization reduces the resulting 512 channels to 384.
This confidence is used for feature fusion, while the rotation attention bias uses $v_r$.

\textbf{Rotation decoder.}
Each of six pre-normalized blocks first applies cross-attention to the patch memory, then self-attention among the 16 queries, and finally a feed-forward network with a 1,536-unit GELU hidden layer. Each sublayer has a residual connection. We use eight heads of width 48 and a dropout probability of $0.1$. The patch memory includes a linear embedding of $2x_p-1$. 

After the final block, layer normalization and a linear map produce two vectors $a,b\in\mathbb R^3$ per query. Writing $\operatorname{unit}(x)=x/\|x\|_2$, we form:
\begin{equation}
 r_1=\operatorname{unit}(a),\quad
 r_2=\operatorname{unit}\bigl(b-(r_1^\top b)r_1\bigr),\quad
 Q=[r_1,\ r_2,\ r_1\times r_2].
\end{equation}

\subsection{Wrist Translation and Regional Boundary Prediction}
\label{app:charm_support}

\textbf{Direct wrist regression.} We use eight directions $d_a=(\cos\alpha_a,\sin\alpha_a)^\top$ with $\alpha_a=(a-1)\pi/4$, $a=1,\ldots,8$. For each crop corner, let $u_p$ denote its normalized image coordinate obtained by applying $K_c^{-1}$ and homogeneous normalization. Let $l_a^-$ and $l_a^+$ be the minimum and maximum of $d_a^\top u_p$ over the corners. The directional midpoint and span are $m_a=(l_a^++l_a^-)/2$ and $L_a=l_a^+-l_a^-$. Concatenating these 16 scalars with $z$ yields a 400-dimensional input. Layer normalization followed by an MLP with two 384-unit GELU hidden layers produces $h_T\in\mathbb R^3$. The direct wrist estimate in meters is $\hat T=(0,0,0.55)^\top+0.2h_T$. The depth offset serves only to parameterize the regression output. At inference, $\hat T$ conditions the risk predictor after PRR. Both SPTS and PRR operate without a learned wrist-depth prior.

\textbf{Boundary parameterization.}
For each region, we concatenate $f_r$, the mean of the 16 regional descriptors, eight spatial statistics, the visibility logit, a 32-dimensional region embedding, and 16 crop descriptors. The resulting 825-dimensional vector is processed by a shared MLP with two 384-unit hidden layers. For each direction, it predicts two boundary offsets, two confidence logits, and one validity logit.

We transform the patch centroid to crop pixels as $320\mu_r-(1/2,1/2)^\top$ and subsequently to normalized camera coordinates. Let $\mu_{ra}$ and $\sigma_{ra}$ denote the directional mean and standard deviation. With $D=320(K_c^{-1})_{1:2,1:2}$, the directional variance is $\sigma_{ra}^2=d_a^\top D(\Sigma_r+10^{-7}I_2)D^\top d_a$. The diagonal offset stabilizes the standard-deviation derivative for concentrated responses. For $b\in\{\mathrm{vis},\mathrm{full}\}$ and $l_a=0.52L_a$, the predicted boundary is parameterized as:
\begin{equation}
 t_{ra}=\frac{\mu_{ra}+1.7\sigma_{ra}-m_a}{l_a},\quad
 o_{ra}=\operatorname{arctanh}\!\left(
 \operatorname{clip}(t_{ra},-0.9,0.9)\right),\quad
 \hat c_{ra}^{b}=m_a+l_a\tanh(o_{ra}+\xi_{ra}^{b}),
\end{equation}
where $\xi_{ra}^{b}$ denotes the learned boundary offset.

\textbf{Boundary selection and weighting.}
Let $p_{ra}^{\mathrm{valid}}$ denote the predicted probability that the full boundary lies within the usable crop along direction $d_a$. Regional visibility $v_r$ determines the support type through $s_r=\mathbf{1}[v_r\geq0.5]$, yielding:
\begin{equation}
\hat c_{ra}=
\begin{cases}
\hat c_{ra}^{\mathrm{vis}}, & s_r=1,\\
\hat c_{ra}^{\mathrm{full}}, & s_r=0.
\end{cases}
\end{equation}

We retain a direction if $p_{ra}^{\mathrm{valid}}\geq0.5$ and the selected support is finite. Let $m_{ra}$ denote the corresponding binary validity mask. The initial observation weights are:
\begin{equation}
 n_r=\sum_{a=1}^{8}m_{ra},\quad
 w_{ra}^{(0)}=\frac{m_{ra}}{\max(1,n_r)}
 \left[s_r+0.25(1-s_r)\right].
 \label{eq:app_region_votes}
\end{equation}

Each nonempty region thus contributes a total initial weight of $1$ or $0.25$, independent of the number of retained directions. 

\section{Support-Plane Estimation and Rotation Refinement}
\label{app:charm_geometry}

\subsection{Supporting Vertices and Translation}
\label{app:charm_vertices}
Let $Y=\sum_{j=1}^3\alpha_jY_j$ be any point on a translated triangle, where $\alpha_j\geq0$, $\sum_j\alpha_j=1$, and each vertex has positive depth. Perspective projection gives:
\begin{equation}
 \pi(Y)=\sum_{j=1}^3\frac{\alpha_jY_{j,z}}{Y_z}\pi(Y_j),
\end{equation}
where the coefficients are nonnegative and sum to one. A linear functional of the projected point therefore attains its maximum at a projected vertex. Equation~\eqref{eq:charm_plane} converts each exact extremum of the full projected region into a supporting plane through the camera center.

For a fixed orientation, all vertices of a region undergo the same translation. Thus:
\begin{equation}
 \max_{j\in\mathcal V_r} n_i^\top(X_j+T)
 =n_i^\top T+\max_{j\in\mathcal V_r} n_i^\top X_j .
\end{equation}

For fixed weights, the gradient of Eq.~\eqref{eq:charm_translation} with respect to $T$ is $A^\top W(AT+h)+\eta T$. Setting this gradient to zero gives Eq.~\eqref{eq:charm_depth_system}. For any nonzero vector $y$, $y^\top B y=\|W^{1/2}Ay\|_2^2+\eta\|y\|_2^2>0$. 

The Huber loss and the two reweighting steps use the same scale $\kappa$:
\begin{equation}
 H_\kappa(e)=
 \begin{cases}
 e^2/2,& |e|\leq\kappa,\\
 \kappa(|e|-\kappa/2),& |e|>\kappa .
 \end{cases}
 \quad
 \operatorname{RMS}_W(e)=
 \sqrt{\frac{\sum_i w_i e_i^2}{\max(\sum_i w_i,10^{-8})}} .
\end{equation}

We set $\eta=10^{-8}+10^{-7}\operatorname{tr}(A^\top W A)/3$. After the initial solve, each of two Huber updates recomputes $w_i=w_i^{(0)}\min(1,\kappa/\max(|e_i|,10^{-8}))$ with $\kappa=0.004$\,m. The validity check uses the singular values of $W^{1/2}A$ before regularization. We require at least three active rows, $\sigma_{\min}>10^{-4}$, $\sigma_{\min}/\sigma_{\max}\geq0.008$, and a weighted root-mean-square residual of at most 18\,mm.  The update starts from the original observation weights at every trial rotation. The fixed number of reweighting steps gives an approximate robust fit. The ridge stabilizes all three coordinates uniformly. 

\subsection{Rotation Jacobian}
\label{app:charm_rotation}
For a fixed supporting vertex $X$, the first-order variation of its plane support under a camera-frame rotation is $n^\top(\delta\omega\times X)=(X\times n)^\top\delta\omega$. This gives Eq.~\eqref{eq:charm_row}.

If several vertices maximize the support, let $\mathcal A_i$ be their index set. The one-sided directional derivative is:
\begin{equation}
 h_i'(R;\delta\omega)
 =\max_{j\in\mathcal A_i}\bigl(X_j(R)\times n_i\bigr)^\top\delta\omega,
\end{equation}
where we linearize using one maximizing vertex and recompute the maximum at each candidate pose. Within a smooth branch, \(A\) depends on the selected image observations, and \(h\) varies with rotation. Holding \(A\), \(W\), and \(\eta\) fixed yields:
\begin{equation}
 B\,\mathrm dT_W=-A^\top W\mathcal J\,\mathrm d\omega,\quad
 \mathrm de=A\,\mathrm dT_W+\mathcal J\,\mathrm d\omega
 =\bigl(I_m-AB^{-1}A^\top W\bigr)\mathcal J\,\mathrm d\omega .
\end{equation}

The term $-AB^{-1}A^\top W\mathcal J$ accounts for the residual change absorbed by re-estimating translation. In particular:
\begin{equation}
 A^\top W\mathcal J_{\rm prof}=\eta B^{-1}A^\top W\mathcal J.
\end{equation}

Thus, for full column rank, the first-order residual change becomes $W$-orthogonal to every translation-induced change as $\eta\to0$. Minimizing $\|W^{1/2}(e+\mathcal J_{\rm prof}\delta\omega)\|_2^2+\lambda\|\delta\omega\|_2^2$ gives Eq.~\eqref{eq:charm_step}.

\section{Conditional Risk for Translation}
\label{app:charm_derivation}

\subsection{Correction Direction and Feasible Interval}
\label{app:charm_interval}
Let $\bar W$ be the robust weights recomputed at $(R_g,T_g)$ and write $H=A^\top\bar W A$. A translation increment $\Delta T$ changes the residuals by $A\Delta T$ exactly at the fixed orientation. The direction in Eq.~\eqref{eq:charm_profile_direction} minimizes the squared norm of this change. The change in the squared fitting objective would also contain a linear term in the current residual. We use the former criterion to select a direction and learn the signed displacement separately.

Writing the lateral block as $D=H_{xy,xy}$ and the cross term as $c=H_{xy,z}$ gives the identity:
\begin{equation}
 \begin{bmatrix}y\\1\end{bmatrix}^{\!\top} H
 \begin{bmatrix}y\\1\end{bmatrix}
 =(y+D^{-1}c)^\top D(y+D^{-1}c)+H_{zz}-c^\top D^{-1}c ,
\end{equation}
where when $D$ is positive definite the unique minimizer is $y=-D^{-1}c$. Define $\gamma=H_{zz}-c^\top D^{-1}c$, the Schur complement of $D$. Then $Hv=\gamma q$, and $u^\top Hu=\gamma u_z^2$. The constraint fixes the depth component of $v$. Minimizing over all unit vectors in $\mathbb R^3$ would instead select a smallest-eigenvalue direction, which may have negligible depth component. After normalization, the residual change for a displacement $su$ has squared weighted norm $s^2 u^\top H u$, and the wrist depth changes by $s u_z$. 

For $z_g=q^\top T_g>0$, scale the viewing ray to $r=T_g/z_g$. Both $r$ and $v$ have unit depth component. Since $Hv=\gamma q$, we have $(r-v)^\top Hv=0$, and hence:
\begin{equation}
 \|\bar W^{1/2}Ar\|_2^2-\|\bar W^{1/2}Av\|_2^2
 =\|\bar W^{1/2}A(r-v)\|_2^2\geq0 .
\end{equation}

Let $z_g=q^\top T_g$ and let $z_{\min}$ be the larger of $0.06$ and $0.010001-\min_j q^\top X_j(R_g)$ in meters. For $z_g\in[z_{\min},2.5]$ we set $\widetilde u_z=\max(u_z,10^{-12})$ for numerical stability and use:
\begin{equation}
 \mathcal I=[-0.20,0.20]\cap
 \left[\frac{z_{\min}-z_g}{\widetilde u_z},\frac{2.5-z_g}{\widetilde u_z}\right],
\end{equation}
where every vertex undergoes the same depth change, the nearest vertex suffices for the lower bound. If the anchor or direction fails the checks, we set $\mathcal I=\{0\}$. A final check of the actual candidate enforces the remaining conditions in Appendix~\ref{app:charm_geometry} with the fixed $\bar W$.

\subsection{Risk Predictor}
\label{app:charm_features}
We use the MANO ordering of the 16 regions and eight directions, with zero weights and residual features for inactive observations. The pooled regional feature is $\bar f=\sum_r v_r f_r/\max(1,\sum_r v_r)$. Define $e_g=AT_g+h(R_g)$ and $\chi=u^\top H u$. The singular-value ratio in Table~\ref{tab:charm_risk_features} is taken from the initial translation solve. All 3D distances are in meters.

\begin{table}[htbp]
\caption{Per-hand inputs to the conditional risk network.}
\label{tab:charm_risk_features}
\centering\small
\begin{tabular}{@{}p{.23\linewidth}p{.59\linewidth}r@{}}
\toprule
Group & Values & Width\\
\midrule
Appearance & $\operatorname{LN}(z)$ and $\operatorname{LN}(\bar f)$ & 768\\
Region statistics & Eight statistics and one visibility probability per region & 144\\
Support observations & Active $e_g/0.01$, $8\operatorname{diag}(\bar W)$ and both confidence maps & 512\\
Crop & Eight directional midpoints and spans & 16\\
Shape & MANO coefficients $\beta$ & 10\\
Wrist and direction & $T_g/0.5$, $\hat T/0.5$, $(\hat T-T_g)/0.05$ and $u$ & 12\\
Geometry & Upper triangle of $H$ (6 entries), $\log(\max(\chi,10^{-8}))/5$, and singular value ratio & 8\\
\midrule
Total & & 1,470\\
\bottomrule
\end{tabular}
\end{table}

\subsection{Statistical Basis of Slope Supervision}
\label{app:charm_slope}
For a fixed hand, define $\Delta_k=J_k^{\rm cam,gt}-(J_k^g+T_g)$, $b_k=u^\top\Delta_k$, and $d_k=\|\Delta_k-b_ku\|_2$. Since $u$ is a unit vector, the axial and transverse errors are orthogonal, which gives:
\begin{equation}
 E(s)=\frac{1}{21}\sum_{k=1}^{21}\|\Delta_k-su\|_2
     =\frac{1}{21}\sum_{k=1}^{21}\sqrt{(s-b_k)^2+d_k^2},
 \label{eq:charm_line_error}
\end{equation}
where the transverse term $d_k$ is independent of $s$. It gives an irreducible component of the error for this direction. Where a summand is smooth, its second derivative is $d_k^2/((s-b_k)^2+d_k^2)^{3/2}\geq0$.

On a labeled example, the target at a feasible knot $s_i=-0.20+0.005(i-1)$ in meters is:
\begin{equation}
 g_i^{\rm gt}=\frac{1}{21}\sum_{k=1}^{21}
 \frac{s_i-b_k}{\max(\sqrt{(s_i-b_k)^2+d_k^2},10^{-12})}.
\end{equation}

At coincident points this convention chooses the zero subgradient. On each worker, let $\mathcal M$ contain the pairs $(n,i)$ of valid hands and feasible knots with finite targets and predictions and a nondegenerate interval containing zero. We use
\begin{equation}
 \mathcal L_{\rm risk}=
 \frac{\sum_{(n,i)\in\mathcal M}
 (\hat g_{ni}-g_{ni}^{\rm gt})^2}{\max(1,|\mathcal M|)},
\end{equation}
where the grid has 81 knots, including zero at index 41. The $10^{-12}$ denominator floor prevents division by zero and affects the exact derivative only within that numerical tolerance.

Let $x$ denote the input features and $Y_i$ the target slope. At each knot, consider the distribution of training pairs included in its loss, weighted as in Appendix~\ref{app:charm_projection}. For an arbitrary scalar prediction $a$:
\begin{equation}
 \mathbb E[(a-Y_i)^2\mid x]
 =\bigl(a-\mathbb E[Y_i\mid x]\bigr)^2+\operatorname{Var}(Y_i\mid x).
\end{equation}

Thus the unrestricted population minimizer is the conditional mean slope. Each distance in Eq.~\eqref{eq:charm_line_error} is 1-Lipschitz in $s$ by the reverse triangle inequality. For a fixed conditional distribution, the difference quotients are bounded by one. Dominated convergence therefore gives:
\begin{equation}
 \frac{\mathrm d}{\mathrm ds}\mathbb E[E(s)\mid x]=\mathbb E[E'(s)\mid x],
\end{equation}
where the sample derivative exists almost surely. For a sample subgradient \(g(s)\), taking conditional expectations of \(E(t)\geq E(s)+g(s)(t-s)\) shows that \(\mathbb E[g(s)\mid x]\) is a subgradient of the conditional risk. This argument fixes the distribution as \(s\) varies. Feasibility masks can select different training populations across knots, and the shared network enforces grid-wide monotonicity. We therefore interpret the learned function as a convex surrogate for conditional error.

\subsection{Risk Minimization}
\label{app:charm_decision}
The cumulative softmax construction can approximate any nondecreasing grid of slopes in $[-1,1]$. For such a sequence $a_1,\ldots,a_{81}$, define:
\begin{equation}
 p_1=\frac{1+a_1}{2},\quad p_i=\frac{a_i-a_{i-1}}2\quad(2\leq i\leq81),\quad
 p_{82}=\frac{1-a_{81}}2 ,
\end{equation}
where these masses are nonnegative, sum to one, and satisfy $2\sum_{l=1}^i p_l-1=a_i$. Positive masses are obtained with logits $\log p_l$, and zero masses are limits of positive ones. The extra mass $p_{82}$ allows the final slope to remain below one.

For successive knots, $\hat g_{i+1}-\hat g_i=2p_{i+1}\geq0$ and $|\hat g_i|\leq1$. The integrated interpolant $\hat R(s)=\int_0^s\hat g(t)\,\mathrm dt$ is convex. Its additive constant has no effect on the minimizer. Within a segment with $s=s_i+t$, $0\leq t\leq h_s=s_{i+1}-s_i$, it satisfies:
\begin{equation}
 \hat R(s_i+t)=\hat R(s_i)+t\hat g_i+
   \frac{t^2}{2h_s}(\hat g_{i+1}-\hat g_i),
\end{equation}
where a strict sign change yields the root $s_i-h_s\hat g_i/(\hat g_{i+1}-\hat g_i)$. Starting from zero, we move downhill until the slope vanishes or a feasible endpoint is reached, selecting the minimizer closest to zero. At optimality, the slope is zero in the interior, nonnegative at the lower bound, and nonpositive at the upper bound.

\section{Training and Optimization}
\label{app:charm_gradient}
\subsection{Loss Definitions}
\label{app:charm_loss_terms}
For a scalar error $e$ and transition scale $b>0$, the smooth $L_1$ loss is:
\begin{equation}
 \rho_b(e)=
 \begin{cases}
 e^2/(2b),& |e|<b,\\
 |e|-b/2,& |e|\geq b,
 \end{cases}
\end{equation}
where regression losses average over supervised coordinates, and masked means use $\max(1,N_{\mathrm{active}})$ as the denominator, yielding zero for empty masks. Patch cross-entropy uses soft labels over 16 regions and background. Visibility BCE targets the visible area fraction wherever the isolated area is defined. Appendix~\ref{app:charm_support} details the direction-specific support masks.

For a relative rotation $U=Q_{\rm pred}^{\top}Q_{\rm gt}$, the angular error in radians is:
\begin{equation}
 d_{\rm rot}(U)=\operatorname{atan2}\!\left(
 \tfrac12\big\|(U_{32}-U_{23},U_{13}-U_{31},U_{21}-U_{12})\big\|_2,\,
 \tfrac12(\operatorname{tr} U-1)\right),
\end{equation}
where wrist errors are averaged over hands and local errors over all 15 joints and hands. Joint and mesh losses use all 21 joints and 778 vertices in wrist-relative coordinates at $R_0$. Direct regression supervises every hand, including failed geometric solves, while camera and risk losses use their respective validity masks.

Let $\mathcal B_v,\mathcal B_a$ denote the visible and full boundary losses, $\mathcal C_v,\mathcal C_a$ their confidence losses, and $\mathcal V$ the extent validity loss. We apply $\rho_1$ to each of the ten shape coefficient errors and $\rho_{0.005}$ to the wrist-relative joint and vertex coordinate errors. We apply $\rho_1$ to the normalized wrist errors $(\hat T-T^{\rm gt})/(0.10\,\mathrm m)$ and $(T_0-T^{\rm gt})/(0.05\,\mathrm m)$ for $\mathcal L_{\rm reg}$ and $\mathcal L_T$, respectively. The latter uses valid solutions before PRR. With $\mathcal L_{\rm risk}$ defined on the feasible knots in Appendix~\ref{app:charm_derivation}, the total loss is:
\begin{equation}
\begin{aligned}
 \mathcal L={}&\mathcal L_{\rm patch}+0.5\mathcal L_{\rm vis}
       +\mathcal L_{\rm root}+\mathcal L_{\rm local}
       +0.2\mathcal L_{\rm shape}+20\mathcal L_{\rm joint}+10\mathcal L_{\rm mesh}\\
 &+0.25\mathcal L_{\rm reg}
       +0.30(\mathcal B_v+\mathcal B_a)
       +0.09(\mathcal C_v+\mathcal C_a+\mathcal V)
       +0.15\mathcal L_T+0.25\mathcal L_{\rm risk}.
\end{aligned}
\label{eq:charm_objective_current}
\end{equation}

\subsection{Backpropagation Through Translation Estimation}
\label{app:charm_bridge}
The camera loss differentiates through the last translation solve at the initial orientation, with the preceding robust weights held fixed.
For a change in the observations, differentiating $BT_0=-A^\top Wh$ with the final $W$ held fixed gives:
\begin{equation}
 B\,\mathrm dT_0
 =-(\mathrm dA)^\top W e
   -A^\top W\bigl((\mathrm dA)T_0+\mathrm dh\bigr)
   -(\mathrm d\eta)T_0,
\end{equation}
where $\mathrm d\eta=(2\cdot10^{-7}/3) \operatorname{tr}(A^\top W\,\mathrm dA)$ for the trace-dependent ridge. Differentiating the support height through the selected vertex and plane normal allows the camera loss to supervise mesh geometry and selected boundaries.

The risk loss trains the slope head and propagates to the fused feature $z$, the pooled regional feature $\bar f$, and the signed residuals of selected planes. In $\bar f$ the visibility weights are detached. To explain the residual path, let $\widetilde T(A)$ be the result of replaying the two Huber reweighting steps and their linear solves at the fixed PRR mesh. We keep the selected support types and base weights fixed, but differentiate these reweighting steps with respect to the plane normals and their supports. Let $\operatorname{sg}$ denote stop-gradient. We form:
\begin{equation}
 T_b = \operatorname{sg}(T_g)+\widetilde T
                 -\operatorname{sg}(\widetilde T),\quad e_b = A T_b+h .
\end{equation}

The forward value is $T_b=T_g$. Its local derivative is $\mathrm d\widetilde T$, so:
\begin{equation}
 \mathrm de_b=(\mathrm dA)T_g + A\,\mathrm d\widetilde T+\mathrm dh .
\end{equation}

For $q=(0,0,1)^\top$, differentiating the unit normal and evaluating the support on an active branch gives:
\begin{equation}
 \mathrm dn_i=-\frac{(I_3-n_i n_i^\top)q}{\sqrt{1+\hat c_i^2}}\,\mathrm d\hat c_i,\quad
 \mathrm dh_i=X_{j_i^\star}(R_g)^\top\mathrm dn_i .
\end{equation}

Thus the residual channel for an active, unclipped observation receives the derivative of $e_{b,i}/0.01$. A change in one boundary can also affect other residuals through $\mathrm d\widetilde T$. The fixed mesh isolates the influence of the selected boundaries on the residuals. This derivative includes the changes in the two robust reweightings. It approximates the effect of varying the boundaries at a fixed refined pose. It does not differentiate the discrete rotation search. The geometry summary, direction, feasible interval, slope targets and the remaining risk inputs are detached. In particular, the direct estimate $\hat T$ conditions the risk prediction but its head receives gradients through $\mathcal L_{\rm reg}$. All heads participate in the same optimizer step. 

\subsection{Projection of the Proposed Parameter Change}
\label{app:charm_projection}
With $N_j$ hands on worker $j$ and $N=\sum_j N_j$, we aggregate the gradient of each local task mean as $g_t=\sum_j(N_j/N)\nabla_\phi\mathcal L_{t,j}$. Local masks are applied before this aggregation. Stack the 15 gradients as rows of $G$ and let $\omega$ contain the coefficients of Eq.~\eqref{eq:charm_objective_current}. We clip the Euclidean norm of $G^\top\omega$ at one and compute the AdamW proposal. Both adaptive scaling and decoupled weight decay contribute to $d_A=\phi-\phi_{\rm AdamW}$.

The feasible set $\{d:Gd\geq0\}$ is a closed convex cone containing zero. The squared distance to $d_A$ is strictly convex, hence the projection is unique. With nonnegative multipliers $\alpha$, the Lagrangian is $\tfrac12\|d-d_A\|_2^2-\alpha^\top Gd$. Stationarity gives $d=d_A+G^\top\alpha$. Substituting this into the Lagrangian and reversing the dual objective sign gives:
\begin{equation}
 \min_{\alpha\geq0}\;\tfrac12\alpha^\top GG^\top\alpha+(Gd_A)^\top\alpha ,
 \quad
 Gd^\star\geq0,\quad\alpha^\top Gd^\star=0,
\end{equation}
where the dual involves only the $15\times15$ Gram matrix and the 15-vector $Gd_A$, both accumulated in double precision. If $Gd_A\geq0$, the proposal is feasible. Otherwise, we normalize nonzero rows, solve the nonnegative dual using an active-set method, and undo the scaling when computing the correction. The designated worker broadcasts the updated parameters, while AdamW retains its clipped-gradient moments. In exact arithmetic, the first-order loss change along $-d^\star$ satisfies $-g_t^\top d^\star\leq0$ for every included smooth task loss.

\section{Data and Evaluation Protocol}
\label{app:charm_splits}

\subsection{Split Composition and Sampling}
\label{app:charm_sampling}
As shown in Table~\ref{tab:charm_splits}, we list the video frame counts of each datasets. We shuffle training clips and distribute disjoint slices of each permutation. Within a clip, we sample a start frame with at least one valid hand and enough remaining frames for a window of eight at stride five. 

\begin{table}[htbp]
\caption{Dataset composition. The in-domain row sums counts across the six subsets. Gen-HumanEgo is evaluated separately.}
\label{tab:charm_splits}
\centering
\small
\begin{tabular*}{\linewidth}{@{\extracolsep{\fill}}lrrrrrc@{}}
\toprule
& \multicolumn{2}{c}{Training} & \multicolumn{3}{c}{Test} & \\
\cmidrule(lr){2-3}\cmidrule(lr){4-6}
Subset & Clips & Frames & Clips & Frames & GT hands & Resolution\\
\midrule
ARCTIC & 277 & 191,818 & 37 & 25,783 & 44,523 & $672\times480$ \\
H2O & 180 & 82,742 & 54 & 30,439 & 60,878 & $832\times480$ \\
HOT3D & 562 & 362,377 & 29 & 25,740 & 42,412 & $480\times480$ \\
OakInk2 & 680 & 748,985 & 258 & 237,591 & 378,084 & $832\times480$ \\
EgoDemo Pro & 1,191 & 1,533,743 & 184 & 195,170 & 390,338 & $608\times480$ \\
EgoDemo Standard & 727 & 1,273,785 & 80 & 156,250 & 312,500 & $608\times480$ \\
\midrule
In-domain & 3,617 & 4,193,450 & 642 & 670,973 & 1,228,735 & --- \\
\midrule
Gen-HumanEgo & --- & --- & 46 & 109,580 & 218,060 & $576\times480$ \\
\bottomrule
\end{tabular*}
\end{table}

\subsection{Metric Definitions}
\label{app:charm_eval}

Let $P_k$ and $G_k$ be the predicted and target camera-space joints, and let $\mathcal K$ index finite target joints for a hand. Define:
\begin{equation}
 D(P,G)=\frac{10^3}{|\mathcal K|}\sum_{k\in\mathcal K}\|P_k-G_k\|_2,
\end{equation}
where CS-MPJPE evaluates $D(P,G)$ directly, WR-MPJPE centers each hand at its wrist, and PA-MPJPE applies least-squares similarity alignment over $\mathcal K$. All 3D errors are averaged over hands. The 2D error averages Euclidean reprojection errors over on-screen ground-truth joints in original image pixels, each capped at the image diagonal.

\textbf{Miss penalties.}
For CS, WR, and 2D, we substitute the side-specific mean MANO hand with zero shape coefficients, identity wrist rotation, and mean finger pose. For an image of width $W$ and height $H$, the replacement wrist in meters is:
\begin{equation}
 T_{\rm miss}=0.5\,\frac{K^{-1}p_{\rm mid}}{q^\top K^{-1}p_{\rm mid}},
 \quad p_{\rm mid}=(W/2,H/2,1)^\top,\quad q=(0,0,1)^\top .
\end{equation}

For PA-MPJPE, a miss receives the root-mean-square radius of the target hand in millimeters as:
\begin{equation}
 10^3\sqrt{\frac{1}{|\mathcal K|}\sum_{k\in\mathcal K}\|G_k-\bar G\|_2^2},
 \quad \bar G=\frac{1}{|\mathcal K|}\sum_{k\in\mathcal K}G_k .
\end{equation}

For a joint $k$ valid in three consecutive matched frames of the same hand within a clip, the jitter is:
\begin{equation}
 10^3\left\|\hat J_{t+1,k}^{\rm cam}-2\hat J_{t,k}^{\rm cam}
                  +\hat J_{t-1,k}^{\rm cam}\right\|_2 ,
\end{equation}
where predictions are in meters. We average over eligible triplets and report millimeters per frame squared. 

In Tables~\ref{tab:egohandbench-single-frame} and~\ref{tab:charmhand-gen-humanego} of the main paper, the four penalized reconstruction errors
cover all on-screen ground-truth hands. F1 uses detection counts, while jitter uses each method's uninterrupted matched triplets. The unpenalized metrics are evaluated on the common set $\mathcal M_{\mathrm{common}}=\bigcap_{m=1}^{8}\mathcal M_m$, where $\mathcal M_m$ denotes the ground-truth hand instances matched by method $m$.

\subsection{Implementation Details}
\label{app:charm_train}
We train CharmHand on eight NVIDIA RTX 5090 GPUs using bfloat16 mixed precision for the visual network. Three GPUs process 728 hand crops each, while the remaining five process 560 each, yielding a global batch size of 4,984. We weight the gradients contributed by each GPU according to its local batch size. Each epoch consists of 400 optimization steps, corresponding to 1,993,600 sampled hand instances with possible repetitions. We adopt AdamW with momentum coefficients $(\beta_1,\beta_2)=(0.9,0.999)$ and weight decay $0.01$. We clip the global gradient norm to $1$ before each AdamW update and preserve the optimizer states of shared parameters and the learning-rate schedule across training stages.

\section{More Qualitative Results}
\label{app:mqr}
We present additional visualizations across the six in-domain test subsets and the in-the-wild dataset. Regional response and attention maps illustrate how the rotation decoder exploits anatomical evidence under occlusion, while mesh overlays and surface error maps highlight the effects of finger articulation and wrist localization on camera-space reconstruction accuracy.

\begin{figure}[!htbp]
\centering
\includegraphics[width=\linewidth]{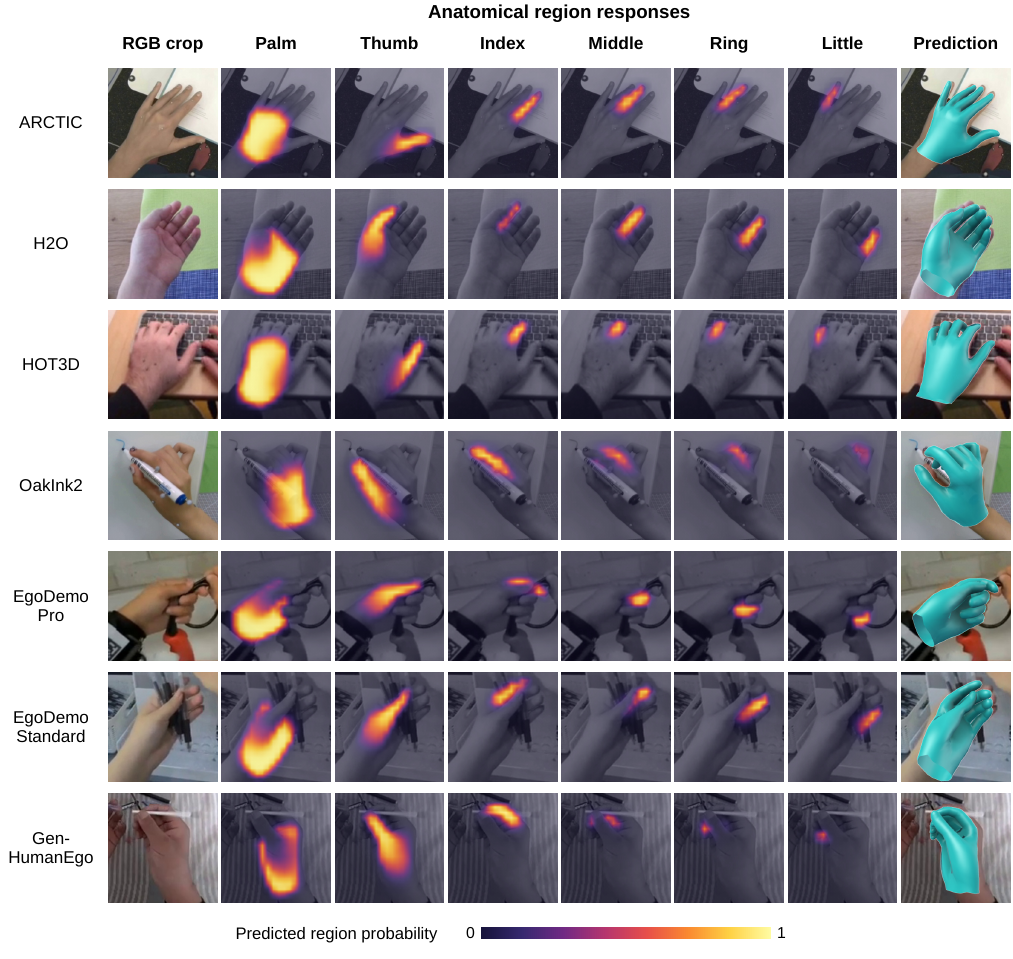}
\caption{\textbf{Visualization of anatomical region responses.}
Each heatmap shows the predicted probability of the palm or the summed probabilities of a finger's three segments. In the Gen-HumanEgo example, the thumb and index finger stand out while the other fingers elicit weak responses. The projected mesh captures the pinch formed by these two fingers.}
\label{fig:charm_more_anatomy}
\end{figure}

\clearpage
\begin{figure}[!htbp]
\centering
\includegraphics[width=\linewidth]{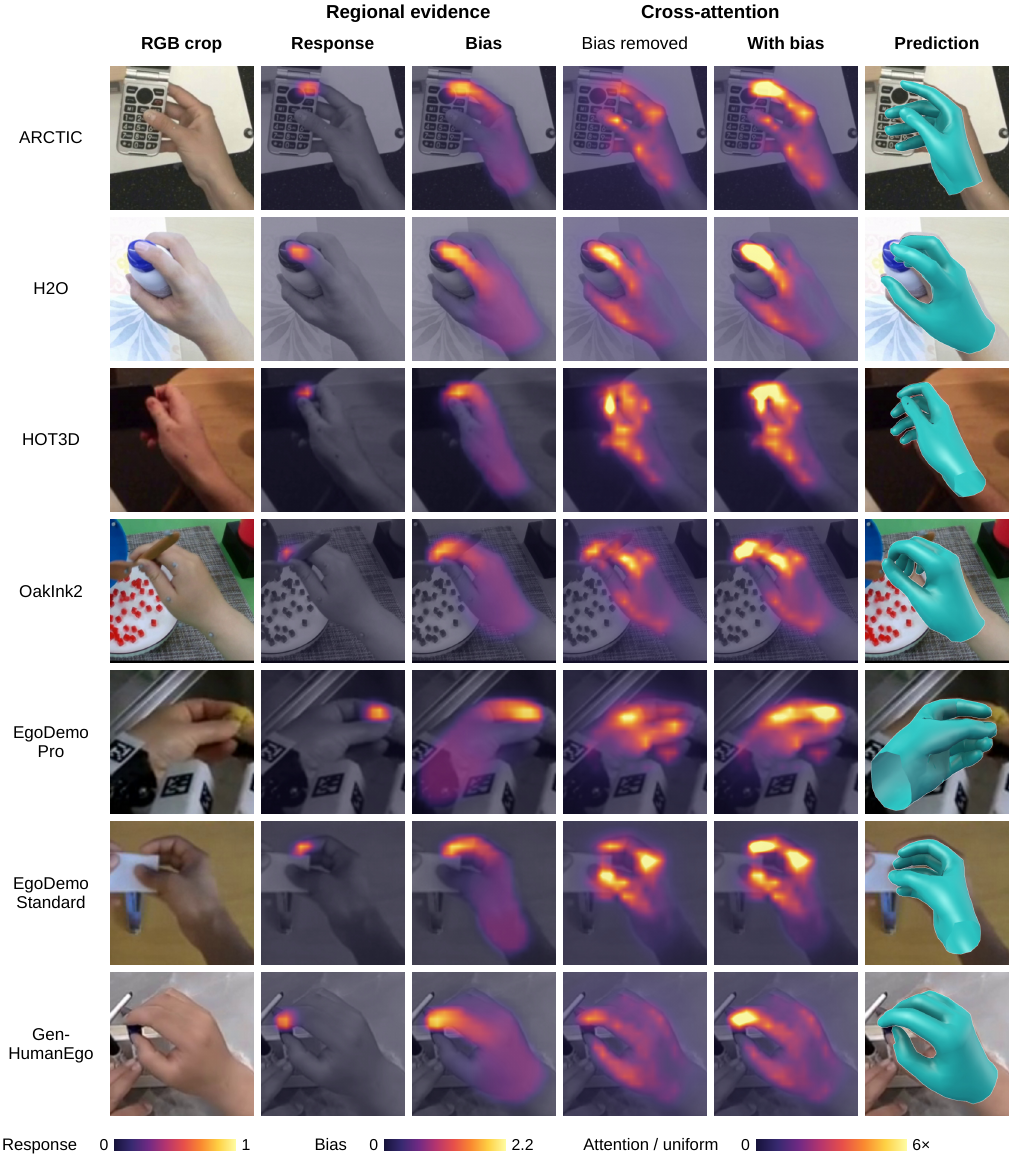}
\caption{\textbf{Effect of regional guidance on rotation query attention.} For the distal index finger, the attention bias combines the responses of kinematically related regions with their visibility scores. We hold queries and keys fixed, recompute attention with and without this bias, and average over eight heads and six blocks. In ARCTIC and Gen-HumanEgo, the bias concentrates attention near the fingertip. The mesh shows the full model's prediction.}
\label{fig:charm_more_guidance}
\end{figure}

\clearpage
\begin{figure}[!htbp]
\centering
\includegraphics[width=\linewidth]{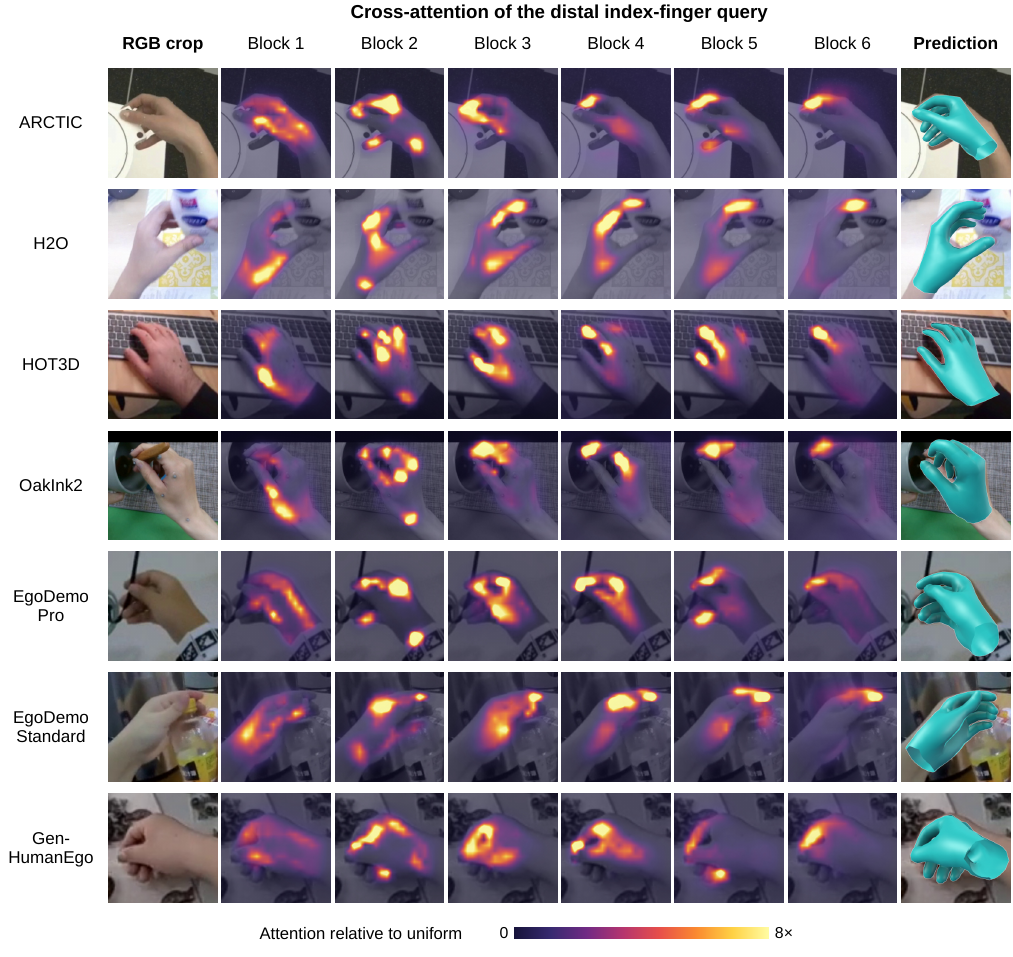}
\caption{\textbf{Evolution of cross-attention across the six RGT blocks.} Each map averages eight attention heads for the distal index-finger query. All blocks receive the same regional bias, but their queries and keys differ. In H2O and HOT3D, early blocks attend to a broad area of the hand, including the palm. Later blocks concentrate more weight near the end of the index finger. }
\label{fig:charm_more_blocks}
\end{figure}

\clearpage
\begin{figure}[!htbp]
\centering
\includegraphics[width=\linewidth]{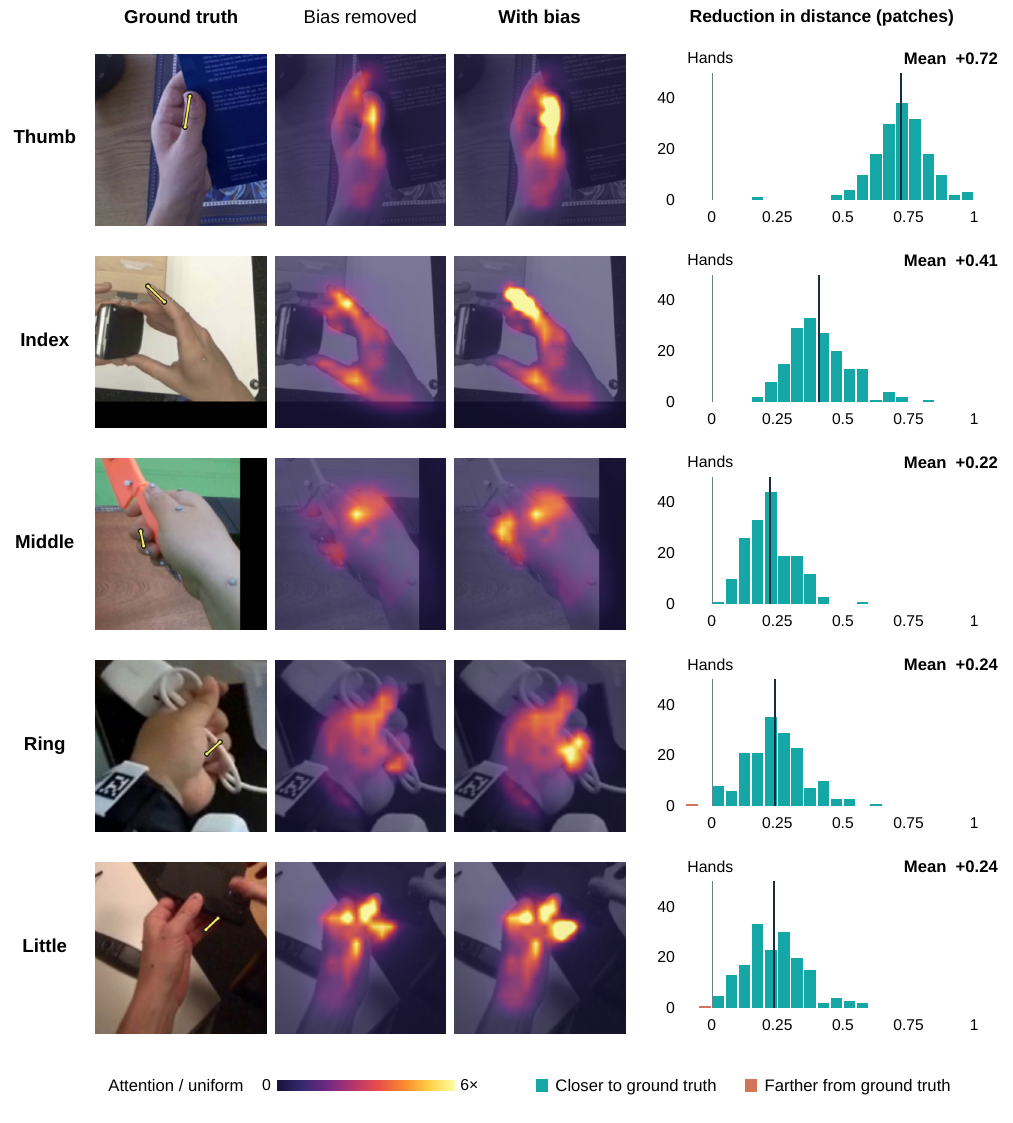}
\caption{ \textbf{Spatial alignment of cross-attention with target finger segments.} Yellow lines mark the projected ground-truth distal segments. For each finger, we measure the attention-weighted distance from patch centers to the segment in patch widths. Histograms show the reduction in distance after adding the regional bias at fixed queries and keys. Dark lines mark the means. On 168 selected hands, the bias
reduces the distance for 838 of 840 hand--finger pairs. The mean falls from 6.47 to 6.10 patches. The thumb shows the largest mean reduction.}
\label{fig:charm_more_localization}
\end{figure}

\clearpage
\begin{figure}[!htbp]
\centering
\includegraphics[width=\linewidth]{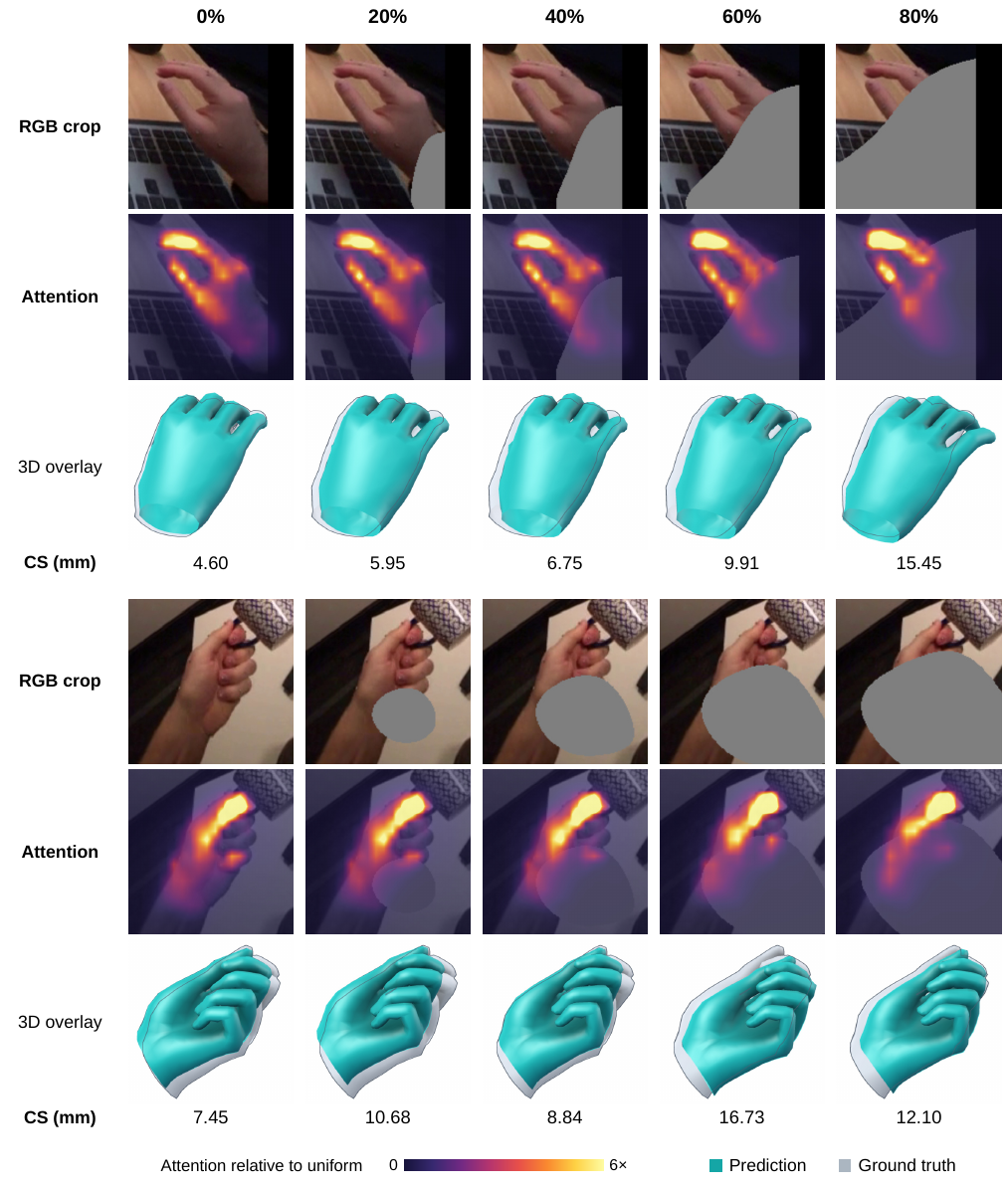}
\caption{\textbf{Attention and reconstruction under controlled occlusion on HOT3D.} We fix the hand box and apply nested gray masks before cropping. Percentages indicate the fraction of the projected MANO silhouette covered by the mask. Each example shows distal index-finger attention, the prediction (teal) over the ground truth (gray), and CS-MPJPE over 21 joints. Error rises steadily in the upper example but peaks at $60\%$ coverage in the lower one, where attention remains concentrated near the exposed fingertip.}
\label{fig:charm_more_occlusion}
\end{figure}

\clearpage
\begin{figure}[!htbp]
\centering
\includegraphics[width=\linewidth]{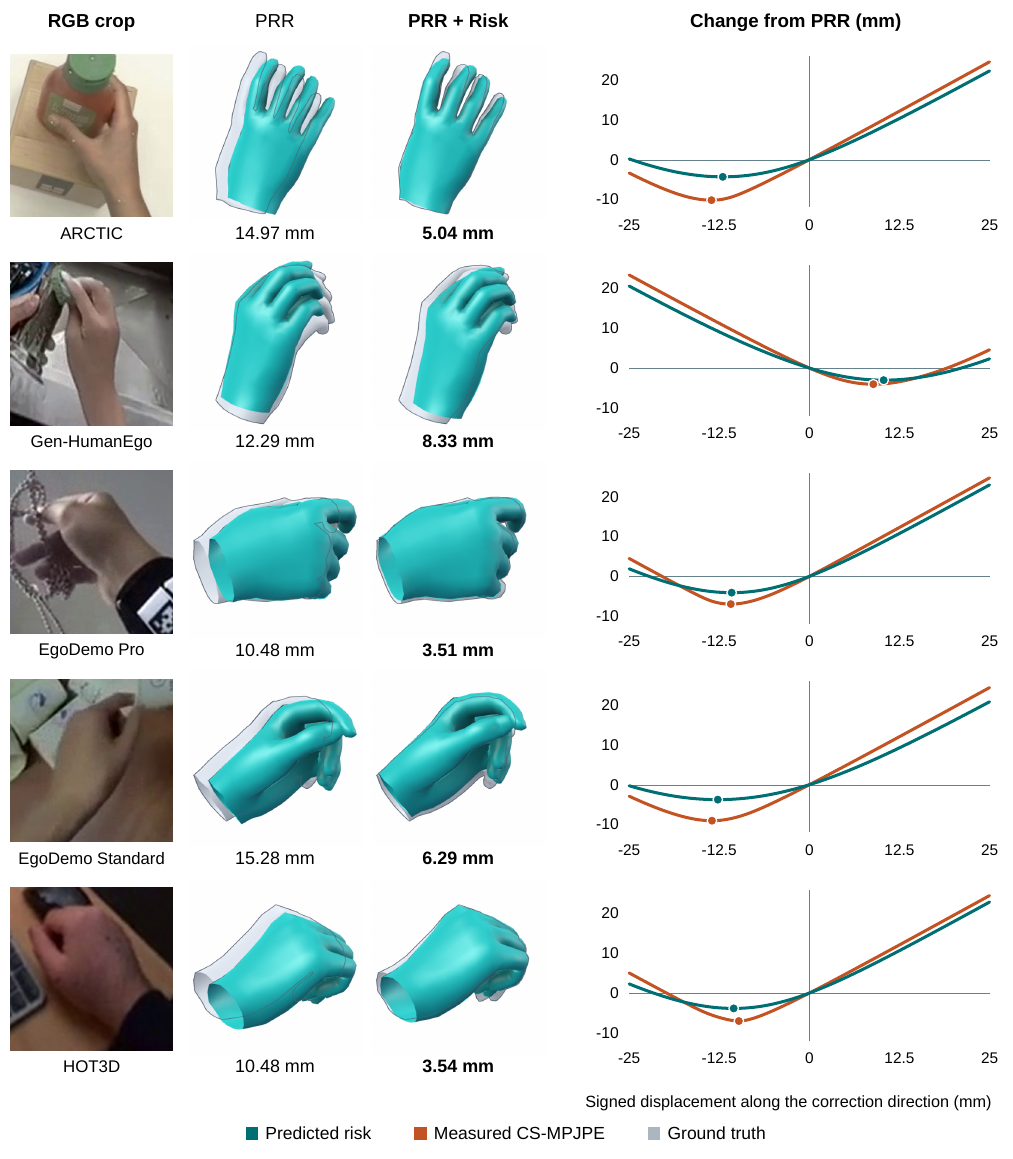}
\caption{\textbf{Wrist translation before and after conditional risk minimization.}
Side views overlay the prediction (teal) on the ground truth (gray). Numbers give CS-MPJPE. Curves show changes in predicted risk and measured CS-MPJPE relative to the profiled rotation refiner (PRR) along the correction direction. Dots mark the respective
minima. In these five corrections, the predicted minima lie close to the measured minima even when the curves differ in magnitude. ARCTIC and Gen-HumanEgo illustrate corrections of opposite signs.}
\label{fig:charm_more_risk}
\end{figure}

\clearpage
\begin{figure}[!htbp]
\centering
\includegraphics[width=\linewidth]{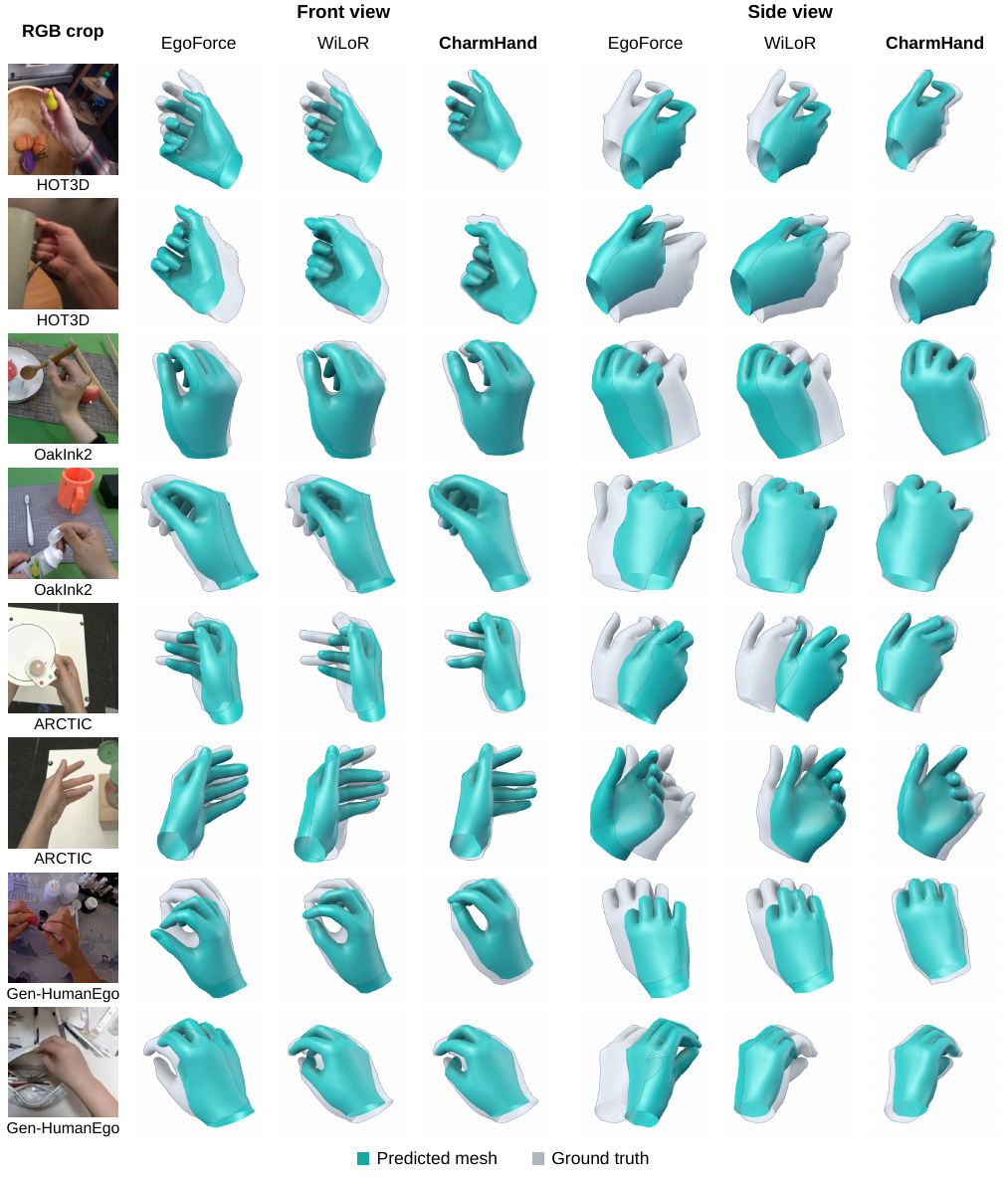}
\caption{\textbf{Additional qualitative comparisons in camera space.} All methods share hand boxes, handedness, and intrinsics. In the first HOT3D example, the side view reveals depth offsets that are less apparent from the front. CS-MPJPE is 50.3, 41.6, and 5.5\,mm for EgoForce, WiLoR, and CharmHand, respectively.}
\label{fig:charm_more_comparison}
\end{figure}

\clearpage
\begin{figure}[!htbp]
\centering
\includegraphics[width=\linewidth]{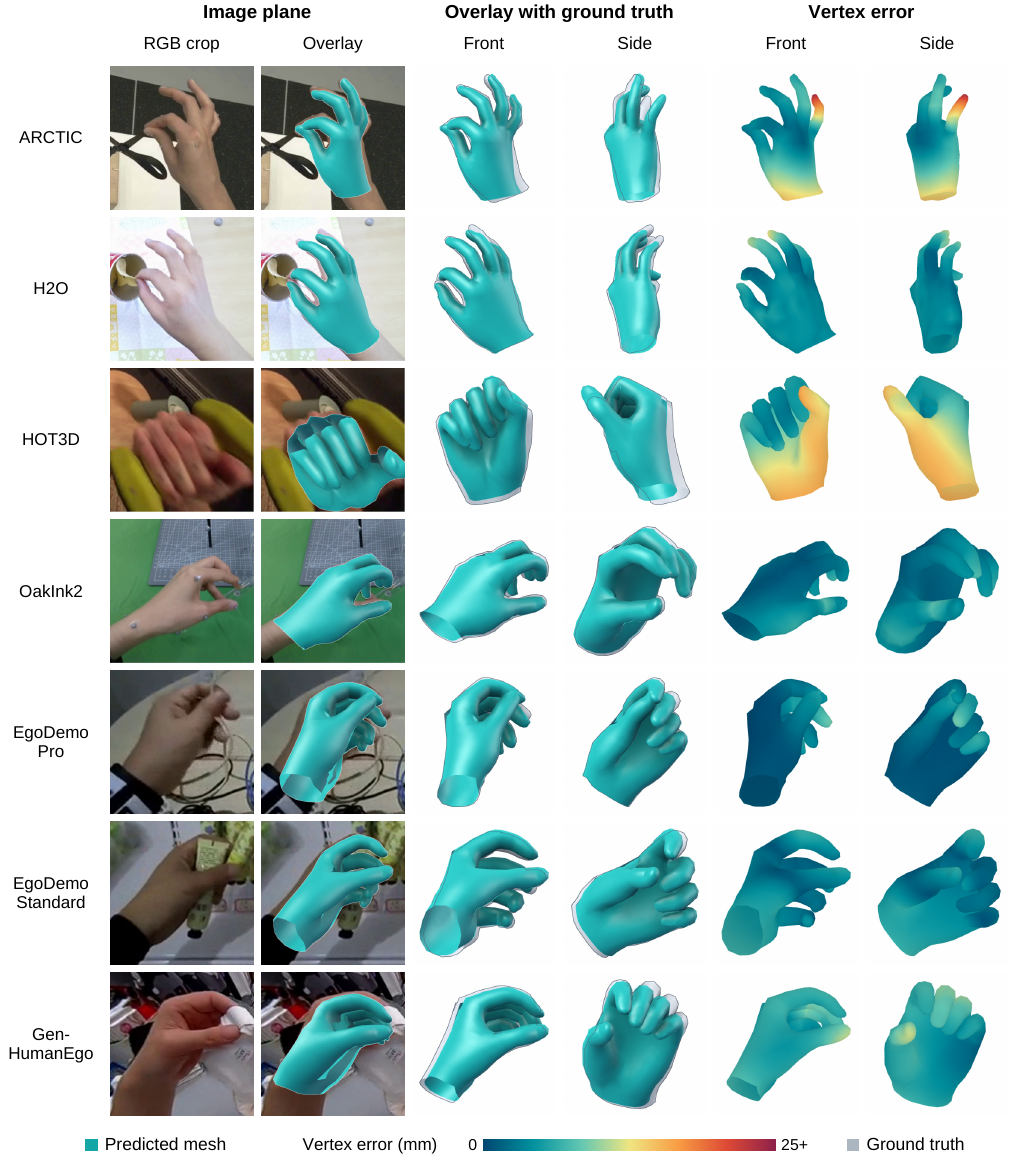}
\caption{\textbf{Spatial distribution of mesh errors.}
The center columns overlay the predicted mesh (teal) on the ground truth (gray). The last two columns show the Euclidean distance between corresponding vertices in camera space, including global translation error. In ARCTIC, the largest deviations occur near a fingertip and the wrist. In HOT3D, larger errors extend across the palm even though several curled fingers align closely.}
\label{fig:charm_more_surface}
\end{figure}

\clearpage
\begin{figure}[!htbp]
\centering
\includegraphics[width=\linewidth]{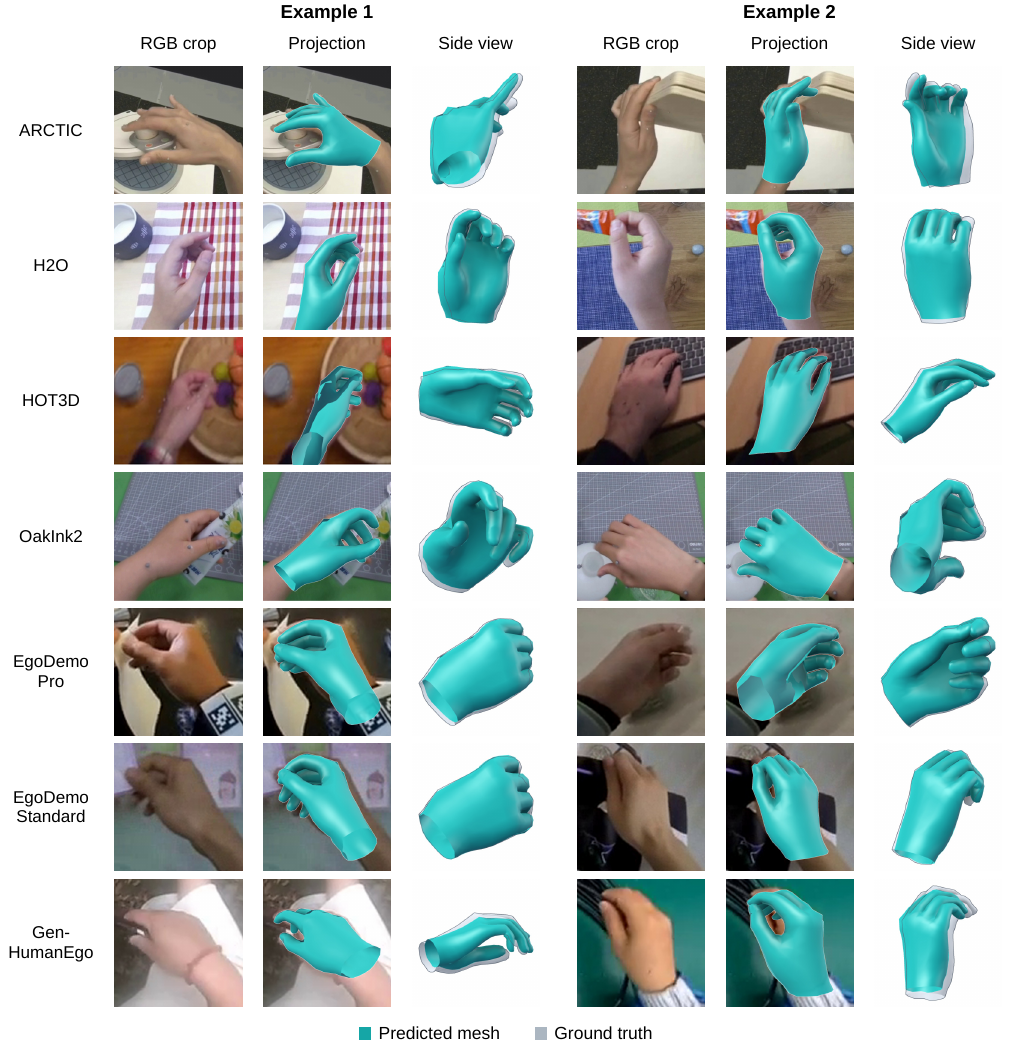}
\caption{\textbf{Finger articulation across viewpoints.}
Each triplet shows an RGB crop, the projected prediction, and a side view against the ground truth.}
\label{fig:charm_more_gestures}
\end{figure}

\clearpage
\begin{figure}[!htbp]
\centering
\includegraphics[width=\linewidth]{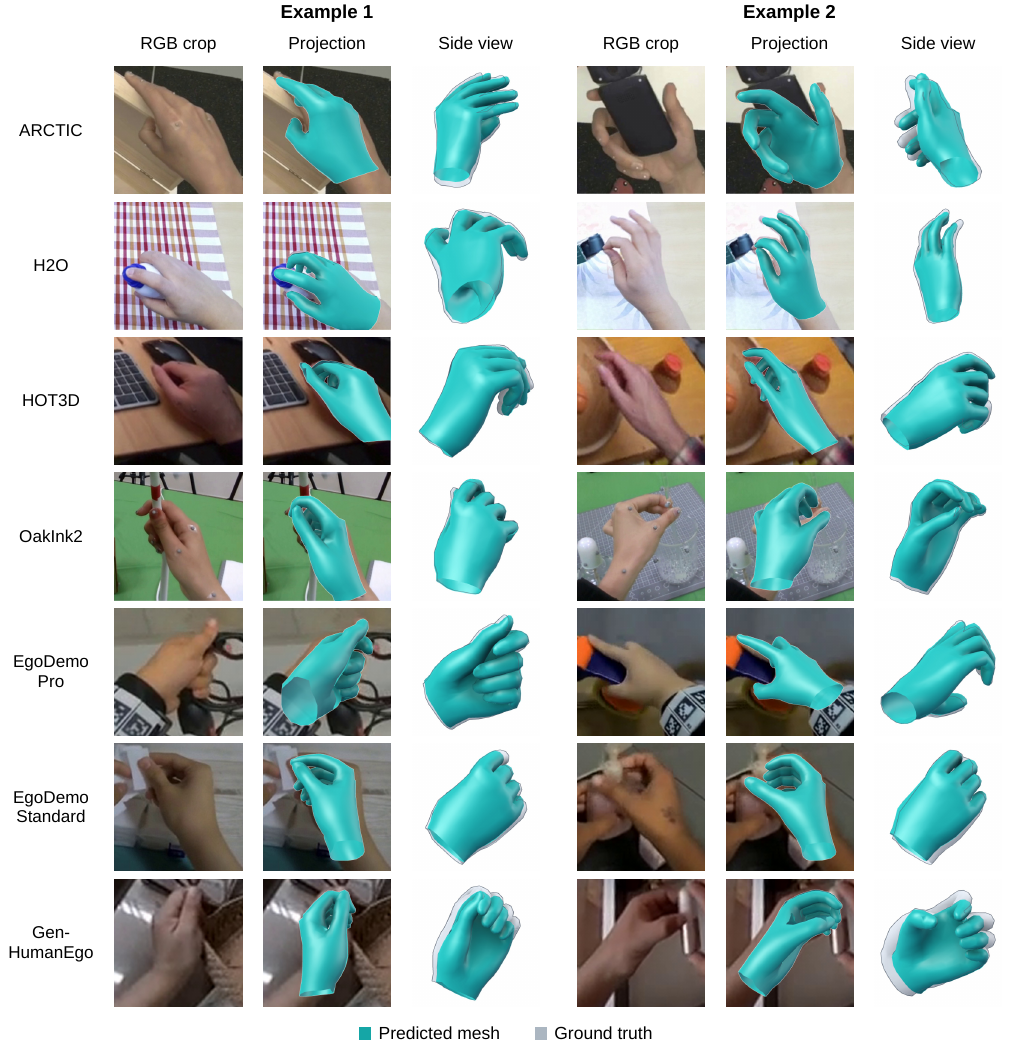}
\caption{\textbf{Grasp reconstruction with partially hidden fingers.}
In the second ARCTIC example, the phone obscures several curled fingers. The projection shows the inferred grip across the occluded area. The side view exposes the spacing between the fingertips and the palm, with small offsets from the ground truth at the fingertips. The H2O examples illustrate how the remaining fingers bend differently around objects of different sizes.}
\label{fig:charm_more_grasps}
\end{figure}

\clearpage
\begin{figure}[!htbp]
\centering
\includegraphics[width=\linewidth]{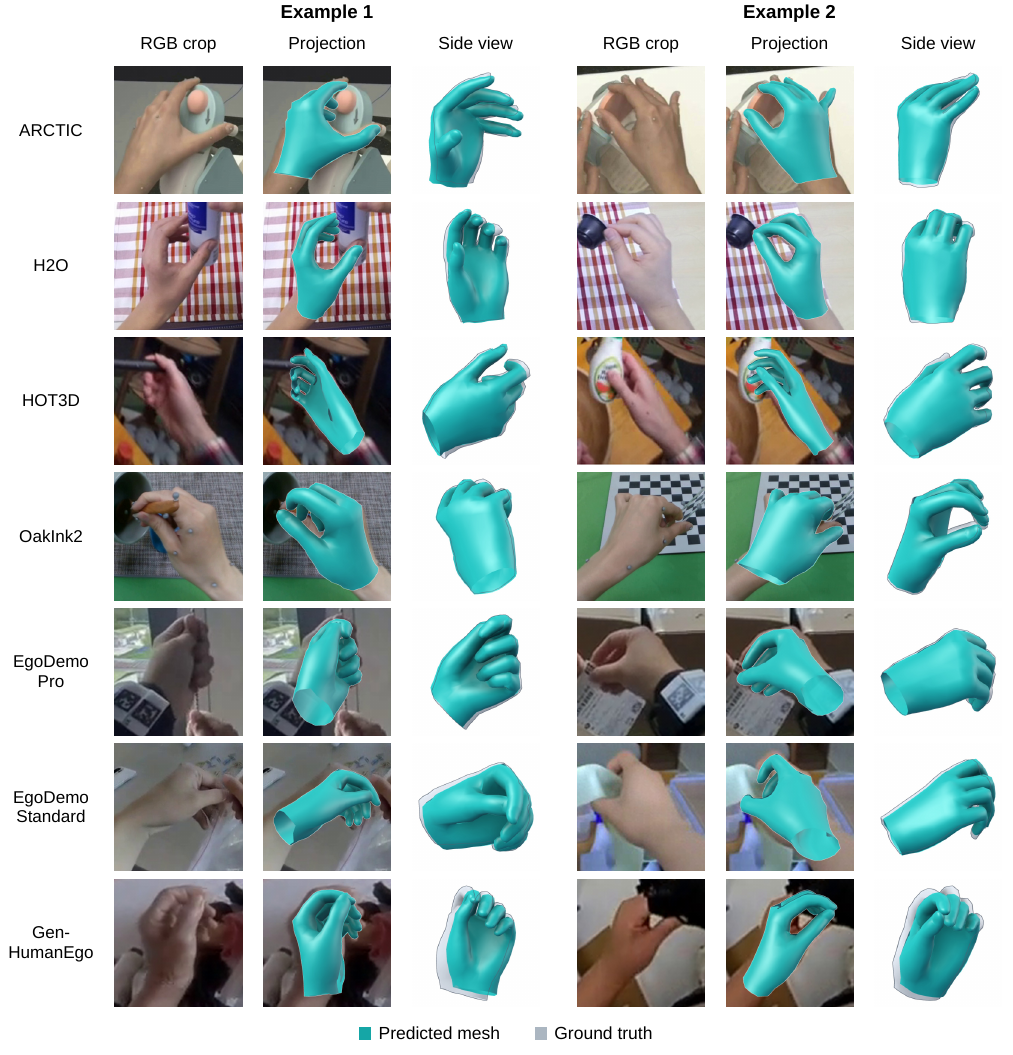}
\caption{\textbf{Finger placement during object manipulation.} We draw the entire predicted mesh over each crop to reveal finger positions hidden by the object. In H2O, the thumb and index finger span the container in the first example and form a narrower opening around the cap in the second. The side views reveal the different degrees of flexion in the remaining fingers.}
\label{fig:charm_more_interactions}
\end{figure}

\clearpage
\begin{figure}[!htbp]
\centering
\includegraphics[width=\linewidth]{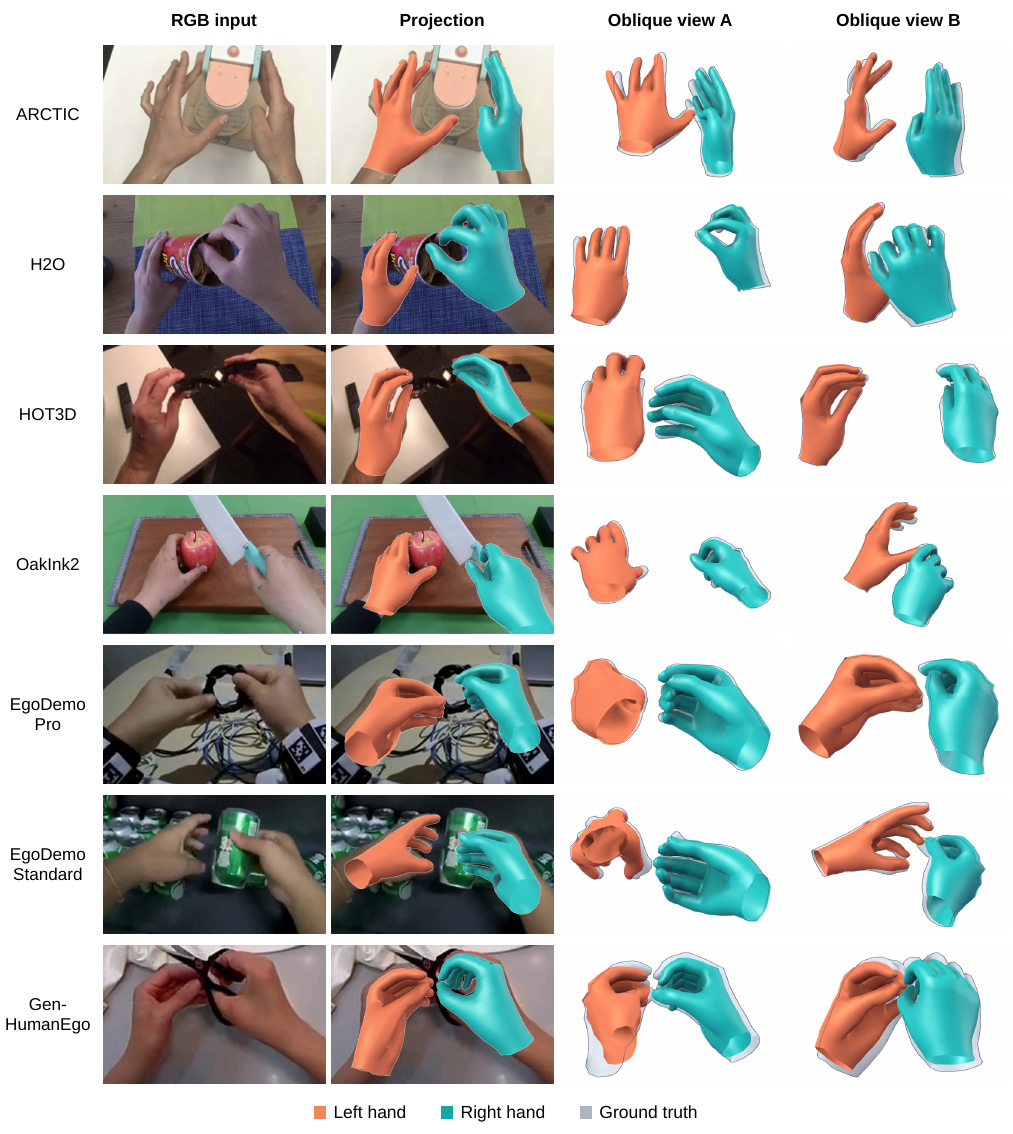}
\caption{\textbf{Independent hand predictions in a shared camera frame.} We reconstruct the left (coral) and right (teal) hands independently and render them together without adjusting their relative positions. In OakInk2, one hand holds the fruit while the other holds the knife closer to the camera. The predicted wrists differ in depth by 113.6\,mm, close to the ground-truth difference of 115.9\,mm. The two oblique views show how this separation affects the apparent spacing between the hands.}
\label{fig:charm_more_pairs}
\end{figure}

\clearpage
\begin{figure}[!htbp]
\centering
\includegraphics[width=\linewidth]{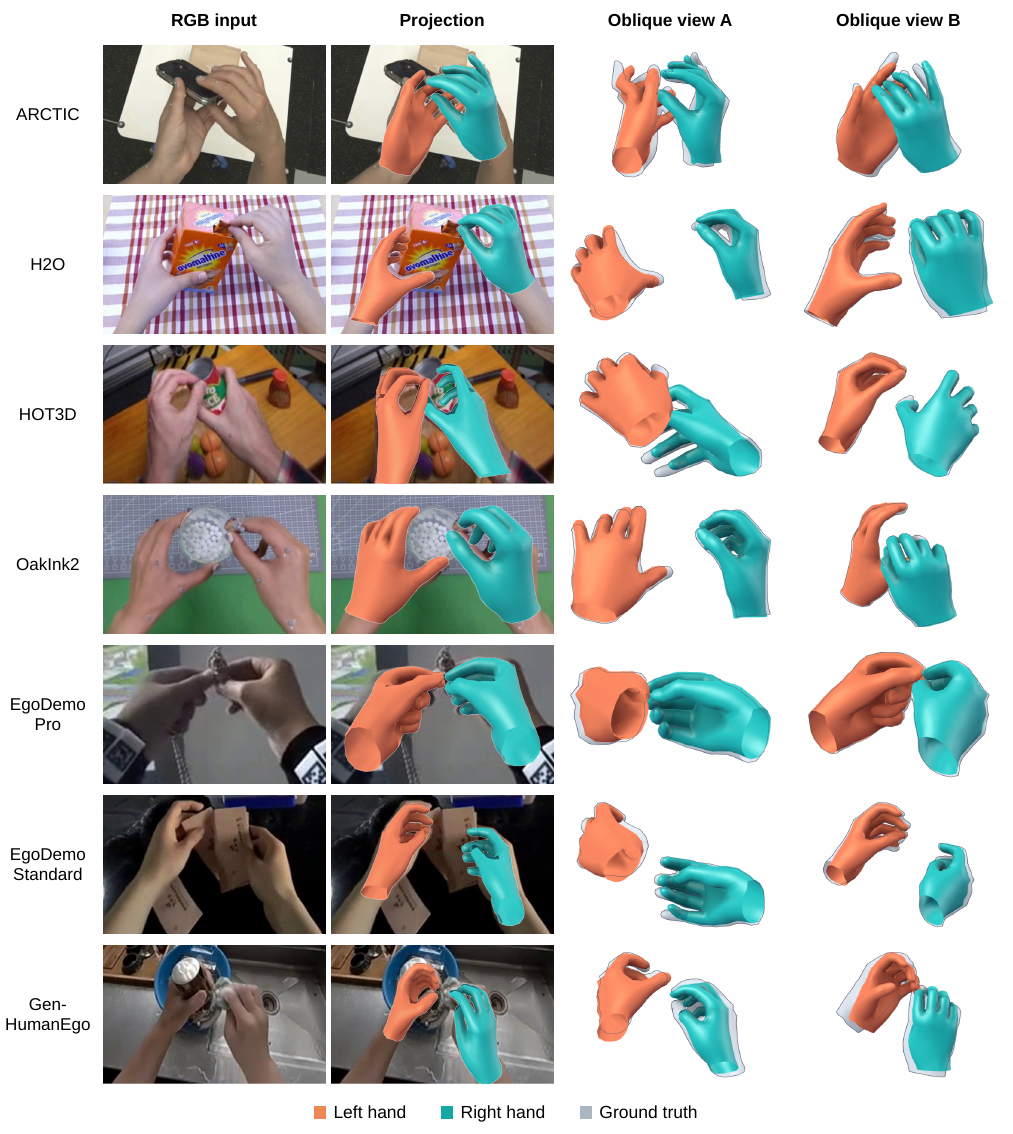}
\caption{\textbf{Two-hand interactions under mutual occlusion.} The two oblique views preserve the relative placement of the left (coral) and right (teal) hands. In HOT3D, the hands overlap in view~A but separate in view~B, exposing the finger configuration around the can. In ARCTIC, view~A separates the two sets of curled fingers that overlap in view~B.}
\label{fig:charm_more_pairs_extra}
\end{figure}
\clearpage

\end{document}